\pdfoutput=1

\documentclass[10pt,twocolumn,letterpaper]{article}

\usepackage[pagenumbers]{cvpr}

\usepackage{graphicx}
\usepackage{amsmath}
\usepackage{amssymb}
\usepackage{amsthm}
\usepackage{bm}
\usepackage{booktabs}
\usepackage{multirow}
\usepackage{array}
\usepackage{xcolor}
\usepackage{colortbl}
\usepackage{pifont}
\usepackage{tikz}
\usepackage{algorithm}
\usepackage{algpseudocode}
\usetikzlibrary{arrows.meta,positioning,calc,fit,backgrounds,shapes.geometric,decorations.pathreplacing}

\definecolor{cvprblue}{rgb}{0.21,0.49,0.74}
\usepackage[pagebackref,breaklinks,colorlinks,allcolors=cvprblue]{hyperref}
\usepackage[capitalize]{cleveref}
\crefname{section}{Sec.}{Secs.}
\Crefname{section}{Section}{Sections}
\crefname{appendix}{App.}{Apps.}
\Crefname{appendix}{Appendix}{Appendices}
\crefname{table}{Tab.}{Tabs.}
\Crefname{table}{Table}{Tables}
\crefname{figure}{Fig.}{Figs.}
\crefname{equation}{Eq.}{Eqs.}
\crefname{algorithm}{Alg.}{Algs.}
\Crefname{algorithm}{Algorithm}{Algorithms}
\newtheorem{proposition}{Proposition}
\crefname{proposition}{Prop.}{Props.}
\Crefname{proposition}{Proposition}{Propositions}

\newcommand{\method}{Intuit-WAM}

\newcommand{\para}[1]{\vspace{2.5pt}\noindent\textbf{#1}}
\newcommand{\E}{\mathbb{E}}
\newcommand{\V}{\mathbb{V}}
\newcommand{\cmark}{\ding{51}}
\newcommand{\xmark}{\ding{55}}
\definecolor{rowours}{HTML}{EAF2EC}


\definecolor{cSee}{HTML}{2C6FB3}   %
\definecolor{cWri}{HTML}{2A9D96}   %
\definecolor{cMem}{HTML}{D9651F}   %
\definecolor{cMemL}{HTML}{F2BC95}  %
\definecolor{cFus}{HTML}{DDB01A}   %
\definecolor{cIma}{HTML}{7B52AB}   %
\definecolor{cAct}{HTML}{2F8F5B}   %
\definecolor{cInk}{HTML}{2B2F36}   %
\definecolor{cGry}{HTML}{7A818C}
\definecolor{cRaw}{HTML}{8A919C}
\definecolor{cExp}{HTML}{BFD9F2}   %
\definecolor{cGrid}{HTML}{E3E6EA}
\definecolor{cAxis}{HTML}{9AA1AB}
\definecolor{cTxt}{HTML}{4A505A}
\definecolor{cFusT}{HTML}{8F7000}   %
\definecolor{sGo}{HTML}{2C6FB3}
\definecolor{sSp}{HTML}{4FB286}
\definecolor{sLo}{HTML}{DB6B1A}
\definecolor{sOb}{HTML}{9A3E7A}
\definecolor{cBad}{HTML}{B5403A}
\tikzset{
  ink/.style={draw=cInk, line width=0.7pt},
  flow/.style={-{Latex[length=2.1mm,width=1.7mm]}, draw=cInk, line width=0.9pt},
  thinflow/.style={-{Latex[length=1.7mm,width=1.4mm]}, draw=cInk, line width=0.7pt},
  panel/.style={rounded corners=5pt, line width=0.9pt},
  box/.style={draw=#1, fill=white, rounded corners=3pt, line width=0.8pt, align=center, inner sep=3pt},
  op/.style={circle, draw=cInk, fill=white, line width=0.8pt, minimum size=5.4mm, inner sep=0pt},
  badge/.style={circle, fill=#1, text=white, font=\bfseries\small, inner sep=0pt, minimum size=5mm},
  pics/eyeopen/.style={code={\draw[line width=0.9pt, #1, fill=white] (-0.34,0) .. controls (-0.16,0.27) and (0.16,0.27) .. (0.34,0) .. controls (0.16,-0.27) and (-0.16,-0.27) .. cycle; \fill[#1] (0,0) circle (0.115); \fill[white] (0.035,0.04) circle (0.032);}},
  pics/eyeclosed/.style={code={\draw[line width=0.9pt, #1] (-0.34,0.06) .. controls (-0.16,-0.2) and (0.16,-0.2) .. (0.34,0.06); \foreach \a/\b/\c/\d in {-0.25/-0.05/-0.33/-0.19, -0.09/-0.12/-0.12/-0.28, 0.09/-0.12/0.12/-0.28, 0.25/-0.05/0.33/-0.19} \draw[line width=0.8pt, #1] (\a,\b) -- (\c,\d);}},
}
\newcommand{\strip}[5]{\foreach \s [count=\i from 0] in {#3} {\filldraw[#5, draw=#4, fill=#4!\s, line width=0.5pt] ({#1+\i*0.2},{#2-0.21}) rectangle ({#1+\i*0.2+0.2},{#2+0.21});}}
\newcommand{\photo}[6]{\begin{scope}\clip[rounded corners=2.5pt] (#2,#3) rectangle ++(#4,#4); \node[inner sep=0pt, anchor=south west] at (#2,#3) {\includegraphics[width=#4cm]{#6}};\end{scope}\draw[rounded corners=2.5pt, #5] (#2,#3) rectangle ++(#4,#4); \coordinate (#1) at ({#2+#4},{#3+#4/2});}

\newcommand{\nAheadFhi}{96}
\newcommand{\nAheadFlo}{92}
\newcommand{\nAheadHandHi}{8}
\newcommand{\nAheadHandLo}{4}
\newcommand{\nAheadRunHi}{5}
\newcommand{\nAheadRunLo}{2}
\newcommand{\nAheadWhi}{81}
\newcommand{\nAheadWlo}{66}
\newcommand{\nBestName}{UNITAS}
\newcommand{\nCamFused}{3.1}
\newcommand{\nCamRaw}{17.1}
\newcommand{\nClusHi}{4.9}
\newcommand{\nClusLo}{1.8}
\newcommand{\nClusP}{3\!\times\!10^{-5}}
\newcommand{\nClusUn}{3.3}
\newcommand{\nConfMemHi}{28.0}
\newcommand{\nConfMemLo}{19.4}
\newcommand{\nDiA}{61.6}
\newcommand{\nDiR}{10.7}
\newcommand{\nFarN}{281}
\newcommand{\nFarNew}{76.9}

\newcommand{\nFarPubC}{6.4}
\newcommand{\nFarPubE}{28.5}
\newcommand{\nFarSuites}{100 on Object, 72 on Goal, 69 on LIBERO-10, and 40 on Spatial}
\newcommand{\nFirstRatio}{0.98}
\newcommand{\nFull}{97.5}
\newcommand{\nFullN}{9{,}775}
\newcommand{\nFullNew}{97.3}
\newcommand{\nFullNewN}{7{,}033}
\newcommand{\nFullStrict}{97.2}
\newcommand{\nFuseMax}{100}
\newcommand{\nFuseMin}{97.0}
\newcommand{\nGcamF}{0.02}
\newcommand{\nGcamW}{0.86}
\newcommand{\nHomeOurs}{99.1}
\newcommand{\nJudgeEight}{1.01}
\newcommand{\nJudgeN}{360}
\newcommand{\nJudgeOne}{1.37}
\newcommand{\nKindCam}{99.2}
\newcommand{\nKindCamE}{50.8}
\newcommand{\nKindLow}{94.8}
\newcommand{\nKindPubTop}{89.1}
\newcommand{\nLater}{6}
\newcommand{\nLightExp}{7.8}
\newcommand{\nLightRaw}{4.0}
\newcommand{\nLimitsBlock}{}
\newcommand{\nLossB}{16}
\newcommand{\nMaxOther}{94.8}
\newcommand{\nMinOther}{67.9}
\newcommand{\nMsAhead}{3.0}
\newcommand{\nMsAll}{105}
\newcommand{\nMsDecN}{490}
\newcommand{\nMsMaxOther}{1{,}313}
\newcommand{\nMsMean}{33}
\newcommand{\nMsMem}{23}
\newcommand{\nMsMinOther}{70}
\newcommand{\nMsOurs}{30}
\newcommand{\nMsRecall}{3.1}
\newcommand{\nMsTail}{60}
\newcommand{\nOne}{97.2}
\newcommand{\nOneClusP}{0.008}
\newcommand{\nOneL}{26}
\newcommand{\nOneP}{1.1\!\times\!10^{-4}}
\newcommand{\nOneW}{63}
\newcommand{\nOurs}{98.1}
\newcommand{\nPall}{2\!\times\!10^{-8}}
\newcommand{\nPicRows}{First step & 39 & 25 & 18 & 15 & 49 & 38 & 32 & 29 \\
Finished, one imagination & 51 & 32 & 22 & 19 & 70 & 51 & 42 & 39 \\
Finished, mean of eight & 37 & 23 & 16 & 14 & 46 & 35 & 30 & 28 \\}
\newcommand{\nPlA}{89.8}
\newcommand{\nProFixN}{200}
\newcommand{\nProFixPos}{6.5}
\newcommand{\nProFixTask}{19.5}
\newcommand{\nProPos}{75.7}
\newcommand{\nProPosBest}{47.7}
\newcommand{\nProPosLost}{0}
\newcommand{\nProPosWon}{137}
\newcommand{\nProTask}{52.4}
\newcommand{\nProTaskLost}{0}
\newcommand{\nProTaskWon}{65}
\newcommand{\nQuartA}{78.6}
\newcommand{\nQuartD}{76.1}
\newcommand{\nQuartFixA}{32.9}
\newcommand{\nQuartFixD}{0.0}
\newcommand{\nRtClean}{85.0}
\newcommand{\nRtRandom}{77.0}
\newcommand{\nStayFhi}{62}
\newcommand{\nStayFlo}{25}
\newcommand{\nStayWhi}{57}
\newcommand{\nStayWlo}{14}
\newcommand{\nStdHi}{99.7}
\newcommand{\nStdLo}{94.7}
\newcommand{\nStrictAll}{97.8}
\newcommand{\nStrictHi}{94.3}
\newcommand{\nStrictLo}{66.3}
\newcommand{\nStripCm}{32}
\newcommand{\nTasks}{1{,}518}
\newcommand{\nToALost}{187}
\newcommand{\nToAWon}{18}
\newcommand{\nToD}{57.6}
\newcommand{\nToELost}{322}
\newcommand{\nToEWon}{11}
\newcommand{\nToFLost}{62}
\newcommand{\nToFWon}{12}
\newcommand{\nToM}{63.6}
\newcommand{\nToP}{82.7}
\newcommand{\nToRLost}{202}
\newcommand{\nToRWon}{11}
\newcommand{\nToULost}{67}
\newcommand{\nToUWon}{1}
\newcommand{\nToZLost}{72}
\newcommand{\nToZWon}{17}
\newcommand{\nVisFa}{15}
\newcommand{\nVisWa}{29}
\newcommand{\nWinB}{66}

\newcommand{\nLawOwnN}{1{,}440}
\newcommand{\nLawOwnR}{0.998}
\newcommand{\nLawOwnDev}{0.01}
\newcommand{\nLawDemoR}{0.86}
\newcommand{\nLawDemoDev}{0.10}
\newcommand{\nLawNewRlo}{0.97}
\newcommand{\nFastTopNew}{1.00}
\newcommand{\nFasterTopNew}{0.17}
\newcommand{\nLoopedTopNew}{0.94}
\newcommand{\nPubFirstLo}{3.9}
\newcommand{\nPubFirstHi}{4.5}

\newcommand{\nEyesM}{4.4}
\newcommand{\nIdentityCaption}{\textbf{One formula for every step.} (a) Gain of the denoising steps along the main directions of the future on changed scenes: measured (dots) and computed with \cref{prop:fusion} (curve, nothing is fitted). Black: medians of standard denoisers (bars: 10\% to 90\%). Colors: steps of three public WAMs inside the plotted range. (b) A complete imagination at a moment of an unseen demonstration: what both cameras will see while the imagined commands are executed (decoded for this figure only), and what they saw.}
\newcommand{\nFalseN}{30}

\newcommand{\nSeedPlusB}{98.0}
\newcommand{\nSeedPlusC}{97.7}
\newcommand{\nSeedFarB}{76.5}
\newcommand{\nSeedFarC}{79.4}

\newcommand{\nLocN}{386}
\newcommand{\nLocMed}{2.0}
\newcommand{\nLocQA}{1.9}
\newcommand{\nLocQB}{1.7}
\newcommand{\nLocQC}{2.0}
\newcommand{\nLocQD}{2.3}
\newcommand{\nLocFive}{92}
\newcommand{\nLocHome}{284}
\newcommand{\nLocFalse}{one}

\newcommand{\nTrFirst}{0.58}
\newcommand{\nTrLast}{0.04}
\newcommand{\nTrRho}{$-0.74$}
\newcommand{\nTrN}{1{,}601}
\newcommand{\nTrWristLo}{0.85}
\newcommand{\nTrWristHi}{0.91}
\newcommand{\nTrNone}{0.85}
\newcommand{\nTrNoneN}{1{,}537}
\newcommand{\nTrSucc}{98.5}
\newcommand{\nDpStdA}{79}
\newcommand{\nDpStdC}{2}
\newcommand{\nDpChA}{77}
\newcommand{\nDpFarA}{59}
\newcommand{\nDpFarC}{18}
\newcommand{\nDpStdSolvedA}{81}
\newcommand{\nDpFarSolvedA}{75}
\newcommand{\nTrMotion}{$-0.91$}
\newcommand{\nTrGaussian}{$-0.92$}
\newcommand{\nTrZoom}{$-0.67$}
\newcommand{\nTrFog}{$-0.82$}
\newcommand{\nTrGlass}{$-0.52$}
\newcommand{\nDpStdO}{0.6}
\newcommand{\nDpChO}{3.2}
\newcommand{\nDpFarO}{4.5}

\newcommand{\nTurnN}{201}
\newcommand{\nTurnHomeN}{108}
\newcommand{\nTurnHomeOurs}{88.0}
\newcommand{\nTurnFarN}{93}
\newcommand{\nTurnFarOurs}{63.4}
\newcommand{\nTurnRoundN}{98}
\newcommand{\nTurnFarPubLo}{4.3}
\newcommand{\nTurnFarPubHi}{29.0}
\newcommand{\nTurnHomePubLo}{88.9}
\newcommand{\nTurnHomePubHi}{91.7}
\newcommand{\nTurnHomePubMinP}{0.29}
\newcommand{\nThMinP}{0.22}
\newcommand{\nThFarLo}{75.1}
\newcommand{\nThFarHi}{76.9}
\newcommand{\nThPlusLo}{97.8}
\newcommand{\nThPlusHi}{98.0}
\newcommand{\nFullKindMean}{97.6}
\newcommand{\nStdSameFront}{91.0}
\newcommand{\nStdMemAlone}{98.2}

\newcommand{\nImagineText}{\Cref{fig:imagine} shows pictures of both kinds. The second row of \cref{fig:imagine}a is computed without the camera, \ie from the hand state, the number of finished grasps, and the instruction. It is blurred and loses small objects, but the larger ones lie near their places in the standard scene (bottom row), although the camera sees a table that no demonstration contains. In \cref{fig:imagine}b, the model imagines both cameras while the hand approaches and grasps the mug; the mug grows and moves as in the real pictures.}
\newcommand{\nFullNewText}{On the \nFullNewN{} tasks outside the development tasks, the success rate is \nFullNew\%.}
\newcommand{\nConfText}{The memory alone loses \nConfMemLo\% to \nConfMemHi\% of the tasks of a group, and the complete model solves most of them. $T$ decides how far to imagine and is no forecast of the success: most tasks in which it falls below 0.1 at some moment are solved, because one fusion usually brings the hand back to a usual way.}
\newcommand{\nStripCaption}{\textbf{A moved memory.} The instruction is \emph{put the wine bottle on top of the cabinet}, and the bottle stands \nStripCm\,cm away from its practiced place (dashed). If the memory stays where it was learned, the hand returns to the practiced place again and again and leaves without the bottle (top). \method{} moves the memory with the bottle and completes the task (bottom).}
\newcommand{\nResultsCaption}{\textbf{Moved objects and new tasks.} Success rate (\%). (a) Published values, same training data (\cref{app:protocol}); gray: no predicted future. (b, c) Our own scenes, all models run by us: (b) displaced objects, by quarter of the distance; (c) displaced and turned by 30$^\circ$ to 180$^\circ$.}
\newcommand{\nProBench}{From \textbf{LIBERO-PRO}~\cite{liberopro}, we report the two changes that ask for another motion: objects at other places (Position) and other goals (Task), with 2{,}000 episodes each.}
\newcommand{\nProBlock}{\para{Objects at other places and new tasks.}
On LIBERO-PRO, \method{} succeeds on \nProPos\% of the episodes with objects at other places and on \nProTask\% of those with other goals, and the best published WAMs on \nProPosBest\% and 37.7\% (\cref{fig:results}a).
On every tenth of these episodes, a fixed memory solves only \nProFixPos\% and \nProFixTask\%.
Systems that plan with a language model and depth images reach more~\cite{onelook,eva}.}
\newcommand{\nKindText}{The lowest rate of \method{} for a kind of change is \nKindLow\%, whereas each public WAM falls to \nKindPubTop\% or less for at least one kind.}
\newcommand{\nSeedText}{With all networks but the reader and $f_\theta$ trained again with two other seeds, it reaches \nSeedPlusB\% and \nSeedPlusC\% (\cref{app:details}).}
\newcommand{\nSeedApp}{\par\para{Random seeds.}
The tables show the networks of seed 0. To measure the influence of the seed, we train the memories, the imagined look, the networks that find the contacts, and the small networks for the hand again with seeds 1 and 2. The reader and $f_\theta$ are shared, and the networks that find the contacts receive 8{,}000 instead of 16{,}000 steps before the novelty is added.
On the \nTasks{} changed tasks, the three models succeed on \nOurs\%, \nSeedPlusB\%, and \nSeedPlusC\%, and in the \nFarN{} displaced scenes on \nFarNew\%, \nSeedFarB\%, and \nSeedFarC\%.}
\newcommand{\nQuartText}{From the nearest to the farthest quarter, the median error of the found places grows from \nLocQA{} to \nLocQD\,cm, and the success rate falls only from \nQuartA\% to \nQuartD\%, but with a fixed memory from \nQuartFixA\% to \nQuartFixD\% (\cref{fig:results}b).}
\newcommand{\nAblationText}{\para{Habit.}
\Cref{tab:ablation} changes one part at a time.
A memory that does not move still solves the tasks of LIBERO-Plus, in which objects are rarely displaced, but only \nDiR\% of the scenes with displaced objects.

\para{Weighing.}
If every picture is trusted as it is, disturbed ones mislead the memory, and \nToELost{} scenes are lost and \nToEWon{} gained. The loss is largest for a moved camera, where the success rate falls from \nKindCam\% to \nKindCamE\%.
If no picture is trusted, \nToZLost{} scenes are lost and \nToZWon{} gained.

\para{Planning.}
Without the foreseen outcome, \nToFLost{} scenes are lost and \nToFWon{} gained.
The other extreme is worse: all steps at every decision lower both rates (\nPlA\% and \nDiA\%) and take \nMsAll\,ms instead of \nMsOurs\,ms; by \cref{prop:later}, a finished imagination has up to twice the squared error of the first step.
With 0.8 or 0.95 in place of 0.9, or 0.05 or 0.2 in place of 0.1, the success rates stay within 2 points (\cref{tab:thresh}).

\para{The whole.}
The two ends of the spectrum are worse than the whole: the memory alone solves \nToM\% of all scenes in \nMsMem\,ms, and a standard denoiser behind our front end \nToP\%. Without the two routines, \nToULost{} scenes are lost and \nToUWon{} gained, most of them with an unfamiliar start pose.}
\newcommand{\nMechCaption}{\textbf{Trust and depth in the closed-loop runs} on the \nTasks{} changed tasks, for every kind of change. (a) Trust $g^k$ in the two cameras (median). (b) Decisions that end after the first step, after one fusion, or that run the later steps. In the others, the arm moves to a familiar start pose, follows the frame, or rises after an empty grasp.}
\newcommand{\nFalseText}{A disturbed picture is rarely mistaken for a moved object: the first look calls a contact moved in only \nFalseN{} of the 8{,}505 tasks of LIBERO-Plus in which no object is added or moved.}
\newcommand{\nStdFrontText}{\emph{Standard denoiser, same front end} puts the standard denoiser of \cref{app:details}, which starts from noise and runs all 16 steps at every decision, in the place of the memory and of $f_\theta$. It receives the same weighed look and the same moved frame.}
\newcommand{\nHumanText}{If the computation is carried over, regularities known from humans and animals should appear too. \Cref{sec:moved} tested the habit; here we test the other two features.

\para{Trust falls with the quality of the picture.}
When visual feedback is blurred, people rely more on their expectation~\cite{koerding2004} and on their other senses~\cite{ernst2002}.
The noise of LIBERO-Plus blurs or fogs the picture of the fixed camera in ten degrees and leaves the wrist camera as it is; \method{} is not told which picture is disturbed.
Its trust in the fixed camera falls from \nTrFirst{} at the first to \nTrLast{} at the last degree (rank correlation \nTrRho{} over \nTrN{} tasks, \nTrSucc\% solved), and its trust in the wrist camera stays between \nTrWristLo{} and \nTrWristHi{} (\cref{fig:human}a).
It thus trusts the more reliable source.

\para{Depth grows when objects are displaced.}
At a decision point, rats sometimes pause as if they deliberated and at other times proceed as if they had already decided~\cite{redish2016}.
In the standard scenes, \nDpStdA\% of the decisions of \method{} end after the first step and \nDpStdC\% run the later steps; under the changes of LIBERO-Plus, \nDpChA\% and 2\%. With displaced objects, these shares are \nDpFarA\% and \nDpFarC\% (\cref{fig:human}b); among the solved scenes, the first share falls from \nDpStdSolvedA\% to \nDpFarSolvedA\%.}
\newcommand{\nHumanCaption}{\textbf{Weighing and planning in the closed-loop runs.} (a) Trust $g^k$ per camera (median; band: quartiles) for ten degrees of blur and fog in the fixed camera. (b) Decisions that end after the first step, after one fusion, or after the later steps (other: \cref{app:results}).}

\title{\method: A World Action Model with Intuition\\as the First Step of Imagination}

\author{Haoyi Zhang\\
Tongji University\\
{\tt\small 2612179@tongji.edu.cn}
}

\begin{document}
\twocolumn[{%
\renewcommand\twocolumn[1][]{#1}%
\maketitle
\vspace{-26pt}
\begin{center}
\captionsetup{type=figure}
\input{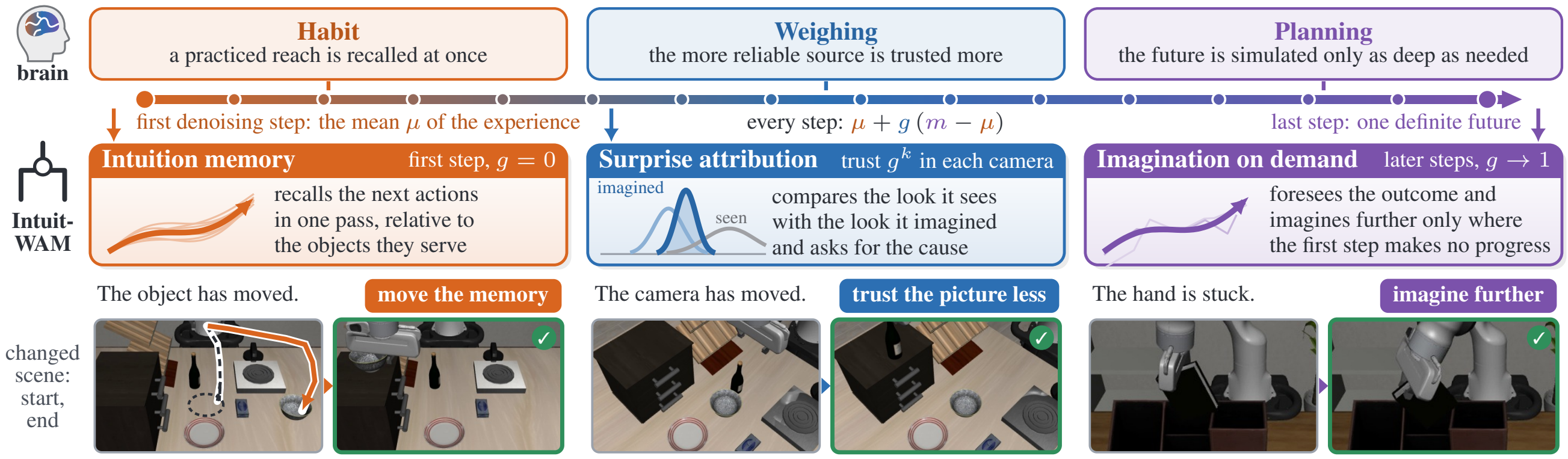}
\captionof{figure}{\textbf{Intuition as the first step of imagination.} Top: three features by which the brain moves between habit and planning. Middle: the denoising steps of a WAM form the same spectrum, from the mean $\mu$ of the experience to one definite future, and \method{} turns each feature into one design. Bottom: a changed scene for each design, at its start and end (dashed: the practiced way).}
\label{fig:teaser}
\end{center}
}]
\begin{abstract}
World action models (WAMs) let a robot imagine the future before it acts, but most of them fix in advance how far they imagine.
A model that always completes its imagination reacts late, one that always stops early cannot imagine further when it is stuck, and both often fail where the scene has changed.
The human brain avoids this choice on a spectrum between habit and planning: it recalls a practiced reach, trusts an unreliable sense less, and plans only to a limited depth.
We show that a WAM already contains this spectrum, because intuition is the first step of its imagination.
The first denoising step returns the mean of the experience, and the linear part of every step weighs this mean against the current draft of the future as humans weigh an expectation against an observation.
The gains of three public WAMs agree with this rule without a fitted parameter.
Built on this finding, \method{} carries three features of the brain over to one WAM.
An \emph{intuition memory} recalls the next actions as the first denoising step, relative to the objects that they serve.
\emph{Surprise attribution} compares the look that the model has imagined with the look that it sees, trusts a disturbed picture less, and moves the memory if an object has moved.
\emph{Imagination on demand} foresees the outcome of the recalled actions and decides whether to act, to fuse, or to run the later steps.
Trained on the standard demonstrations and pictures recombined from them, \method{} succeeds on \nOurs\% of \nTasks{} changed tasks of LIBERO-Plus, where nine public WAMs reach \nMinOther\% to \nMaxOther\%, and on \nProPos\% of the LIBERO-PRO episodes with moved objects, where the best published WAM that we found reaches \nProPosBest\%.
On the same GPU, it decides in \nMsOurs\,ms and the fastest of the nine in \nMsMinOther\,ms.
As in human perception, its trust in a camera falls as the picture is blurred, although it is never told which picture is disturbed.
\end{abstract}

\section{Introduction}
\label{sec:intro}

Reaching for one's own cup takes no thought.
If the cup has been moved, the same reach goes to the new place, and if the room is dim, the reach relies more on what the scene should look like.
Only when something does not go as usual does the person stop and think~\cite{logan1988,yin2006,daw2005}.
World action models (WAMs), which predict how a scene will evolve together with the actions of a robot~\cite{dreamzero,fastwam,uva,vpp,grone,wamsurvey}, work differently.
Foresight distinguishes WAMs from policies that only react, but it is also their main cost: the future and the actions are generated together in many denoising steps, and most WAMs spend the same steps on every decision, familiar or new.
The core problem of this paper is how far a WAM should imagine before it acts.

No fixed depth solves this problem, because three demands have to be met at once.
A familiar situation calls for a \emph{prompt} answer.
A changed scene calls for an \emph{adapted} answer, and the adaptation depends on the cause of the change: a disturbed picture calls for trust in the experience, whereas a moved object calls for a different motion.
A situation in which the experience makes no progress calls for \emph{further imagination}.
Existing WAMs meet these demands only in part.
Models that complete the imagination at every decision~\cite{dreamzero,uva,cosmospolicy,unitas} keep the full foresight but pay for it each time.
Models that shorten the imagination~\cite{anystepwam,edgewam,lightwam,efficientwam,realtimewam,cliffstop} are faster, but most of them give every decision the same depth.
Fast and slow systems~\cite{padwam,fastinslow,hume,dreamnec,cuevla,whentotrust,imwm} place a second, fast model beside the slow one, so that two models have to be trained and their answers reconciled, for example by a learned gate or a fixed rate.
Moreover, a prompt answer repeats the demonstrations: policies that solve almost all standard tasks of LIBERO fail on most of them once objects are moved~\cite{liberopro}.
No single process meets all three demands.

The brain meets the three demands within one mechanism.
Habit and planning are often described as two systems~\cite{daw2005,dolan2013}, but human choices reveal a spectrum between them: people plan to a limited depth, leave the rest to habit, and plan less deeply when time is short~\cite{keramati2016}.
Three features characterize this mechanism (\cref{fig:teaser}, top).
First, a practiced movement is \emph{recalled} rather than computed~\cite{logan1988,yin2006}, and motor memories are linked to the contacts that a movement brings about~\cite{mcgarity2020}.
Second, expectation and senses are \emph{weighed} by their reliability~\cite{koerding2004,ernst2002}, and the cause of a mismatch is inferred before the behavior adapts~\cite{koerding2007,heald2021}.
Third, when the experience does not settle a choice, animals pause and \emph{simulate} the options ahead~\cite{redish2016,johnson2007}.

Our key insight is that the denoiser of a WAM already contains such a spectrum, with intuition as its first step.
In its linear part, every denoising step computes $\mu+g\,(m-\mu)$: it weighs the mean $\mu$ of what the demonstrations have shown against the current draft $m$ of the future, and the gain $g$ is the ratio with which humans weigh an expectation against an observation~\cite{koerding2004,ernst2002}.
At the first step, the draft is pure noise, so that $g=0$ and the answer is the mean of the experience: a habit in the brain, the \emph{intuition} of the model, which a network can learn by regression.
As the noise falls, $g$ grows to 1, and the answer settles on one of the demonstrated futures, \ie a finished plan.
A WAM therefore needs no second system for its intuition: \emph{intuition, fusion, and prediction are the beginning, the middle, and the end of one imagination}.

\begin{figure*}[t]
\centering
\resizebox{\textwidth}{!}{\input{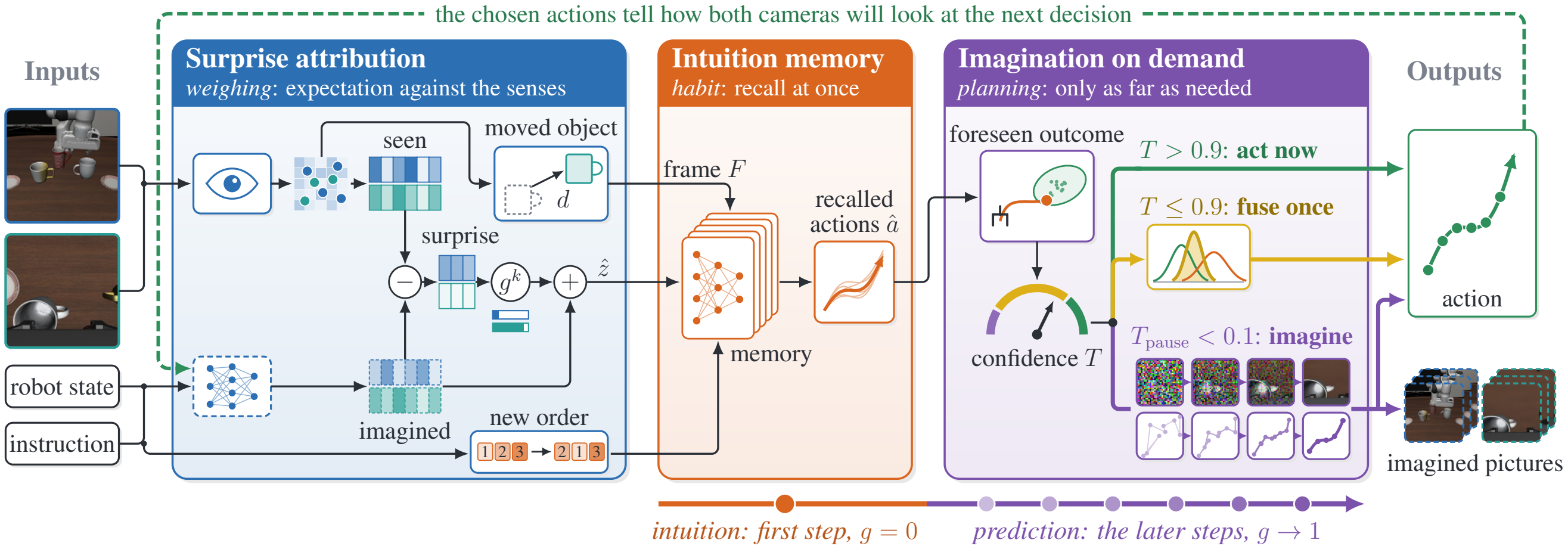}}
\caption{\textbf{Overview of \method{}.} \emph{Surprise attribution}: the look that the model has \emph{imagined} for both cameras (fixed: blue; wrist: teal) is compared with the look as \emph{seen}. A disturbed picture lowers the trust $g^k$, and an object at another place or a new order of known contacts moves the memory by the frame $F$. \emph{Intuition memory}: the memory recalls the actions $\hat a$ in one pass, \ie the \emph{first step} of the imagination. \emph{Imagination on demand}: the \emph{foreseen outcome} of these actions (orange) is compared with the usual outcomes (green), and the confidence $T$ selects the depth: act now, fuse once, or run the \emph{later steps}, which complete the actions and the pictures that both cameras will see.}
\label{fig:framework}
\end{figure*}

Inspired by the brain and built on this formula, \method{} moves along the spectrum as the situation requires (\cref{fig:framework}).
An \emph{intuition memory} emulates habit. It computes the first denoising step by regression, recalls the next actions in \nMsRecall\,ms, and is tied to the contacts of a task, such as grasps and releases, so that it can move with an object.
\emph{Surprise attribution} emulates the weighing of expectation and senses. The model imagines how both cameras will look after its actions and compares this look with the one that they show. A disturbed picture receives less weight, and a moved object or a new order of known contacts moves the memory by the smallest change that explains what the model sees and reads.
\emph{Imagination on demand} emulates planning of adaptive depth. The foreseen outcome of the recalled actions and the length of a pause give the confidence $T$, which decides whether the robot acts at once, corrects the recalled actions by the usual outcome, or completes its imagination, including the pictures that both cameras will see, in the later denoising steps.
Together, the three designs answer the three demands: the memory is prompt, the attribution adapts it, and the later steps are reserved for situations in which the experience makes no progress.

The contributions of this paper are as follows.
\begin{itemize}
    \item \textbf{Intuition as the first step of imagination.} We prove that a WAM starts from the answer of a regression on its demonstrations and that the linear part of each later step is a precision-weighted fusion of this answer with the current draft, for every distribution of demonstrations. Standard denoisers and three public WAMs with 0.7 to 6.7 billion parameters follow this rule with the spread of their own imaginations and no fitted parameter ($R^2\geq\nLawNewRlo$). To our knowledge, no earlier work reads intuition, fusion, and prediction in a WAM as the steps of one imagination.
    \item \textbf{A brain-inspired WAM built as one process.} \method{} carries the spectrum between habit and planning over to one denoiser, without a trained gate: it recalls, weighs, or imagines further by the cause of its surprise. To our knowledge, it is the first WAM that chooses between recall, moved recall, and imagination in this way.
    \item \textbf{Evidence for performance and mechanism.} On four benchmarks~\cite{libero,liberoplus,liberopro,robotwin}, we compare \method{} with public WAMs, nine of which we run ourselves on the same tasks. Trained without any scene of the changed benchmarks, it is faster than each of the nine and, on LIBERO-Plus, more successful than each of them and than a fast and slow system with published results there~\cite{padwam}. Every design matters for the changes that it is made for, and trust and depth vary with the situation as in experiments with humans and animals.
\end{itemize}

\section{Related Work}
\label{sec:related}

\para{World action models.}
WAMs add a model of the future to policies that map observations and instructions to actions~\cite{openvla,pizero,openvlaoft,diffusionpolicy}.
Most denoise future and actions jointly~\cite{uva,dreamzero,cosmospolicy}, often with a large video backbone~\cite{wan} or in the feature space of a frozen encoder~\cite{dinowam,latentsem}, as \method{} does; others imagine subgoals~\cite{gowam}, learn the latent space of the future~\cite{e2ewam}, or predict in 3D~\cite{unitas}.
To save time, the future video is left out at test time~\cite{fastwam,simplewam} or made inexpensive~\cite{fasterwam,lightwam}, or the denoising is shortened~\cite{consistencypolicy,anystepwam,realtimewam,edgewam,simplevla,flashwam,loopedwam,driftwam,mars,cliffstop,groundsteps}.
Studies find that one step often suffices~\cite{onestepenough,onestepwam}, that regression can match the denoising~\cite{directact,minerva,mip,residualmodel}, and that a predicted future helps almost entirely through the first step~\cite{wamgeneralize}.
AdaFlow~\cite{adaflow} sets the step size of a flow policy by an estimated variance and needs one step where the actions are unimodal.
Our analysis explains why such short paths work, and \method{} judges from the foreseen outcome of its first step whether this step is enough.

\para{Fast and slow systems.}
Dual-system policies couple a slow with a fast model~\cite{robodual,fastinslow,hume}.
PAD-WAM~\cite{padwam} learns a gate between a direct and a predictive branch from returns, GateWAM~\cite{gatewam} and SANTS~\cite{sants} learn when future guidance is needed and where to stop, Looped-WAM~\cite{loopedwamb} and DyWAM~\cite{dywam} learn gates and routers that set the depth of each decision, IMWM~\cite{imwm} scores the plans of a world model with an additional intuition model, and others decide when to reason or to replan~\cite{dreamnec,whentotrust,rethink,cuevla,calibwam}.
In \method{}, the fast answer is the first step of the imagination itself, and the depth follows from a comparison with the demonstrations, without a trained gate, rewards, or rollouts.

\para{Brain-inspired robot learning.}
Recent robot models borrow the anatomy of the brain, with separate modules for cortex, cerebellum, and spinal cord~\cite{neurovla,saivla,cerevla} or for a reasoning and an acting brain~\cite{awam}, or its spiking neurons~\cite{spikingwam}.
Others control robots by active inference~\cite{deepaif}, and Han \etal~\cite{han2024} describe habitual and goal-directed behavior by the prior and the posterior of one intention.
We carry over a computation, not an anatomy: a denoising step computes the rule by which humans weigh an expectation against an observation, and habit and planning are its two ends.

\para{Regression and generation.}
The first step from pure noise is known to return the mean of the data~\cite{zerosnr,iwam,diagnosewam,sigmashift}, a sample to have twice the squared error of the mean~\cite{perceptiondistortion}, and image denoisers to be close to linear at high noise~\cite{gaussianscore,lineardenoiser}; other models start the diffusion from a regressed mean, variance, or action~\cite{card,priorgrad,corrdiff,cwgen,nsdiff,leap,steppolicy,recallflow,hive,prism}.
We read these facts together: \emph{every} step of a WAM weighs the experience against the draft, from recall to decision.

\para{Surprise and changed scenes.}
The surprise of a world model serves to reject corrupted observations~\cite{wiser}, to correct its latent state with a fixed or a learned gain~\cite{feedbackwm,drjepa}, or to tell a broken sensor from a changed world and raise an alarm~\cite{sensorbreak}; others improve features and training~\cite{stwam,sawam,wamrobust}.
A motion can be described relative to an object to learn from few demonstrations~\cite{tpgmm,coarsetofine,dinobot}, to generate more of them~\cite{mimicgen,demogen}, or to denoise in several frames~\cite{mof}, object-centric and equivariant networks build such structure in~\cite{equidiff,oawam}, and the inputs of a frozen policy can be brought back to the practiced arrangement with a planner or an external detector~\cite{reframe,shiftback}.
In \method{}, the cause of the surprise selects the answer without planner or depth sensor: less trust, a moved memory, or imagination.

\section{Method}
\label{sec:method}

\Cref{sec:analysis} derives the spectrum from the denoiser of a WAM, and the three designs of \method{} (\cref{fig:framework}) follow the three features of the brain (\cref{sec:memory,sec:expect,sec:depth}).

\subsection{From Habit to Planning in One Formula}
\label{sec:analysis}

At decision time $t$, the context $c$ consists of the pictures of both cameras, the robot state, and the instruction.
Let $x_0=(a,v)$ collect the next commands $a$ and the \emph{visual future} $v$, \ie what the cameras will see while these commands are executed.
A diffusion WAM learns the denoiser $D_s(m_s,c)=\E[x_0\mid m_s,c]$~\cite{ddpm}.
Its input is a \emph{draft} of the future, the noisy sample $m_s=x_0+\varepsilon_s$ with independent zero-mean noise $\varepsilon_s$ of covariance $R_s$.
At test time, the WAM starts from pure noise ($s=S$) and applies $D_s$ at falling levels $s$~\cite{ddim}.
Let $\mu=\E[x_0\mid c]$ be the mean of the experience and $P$ its covariance.

\begin{proposition}[Intuition is the first step]
\label{prop:first}
If the first draft is pure noise, \ie $m_S$ carries no information about $x_0$, then $D_S(m_S,c)=\mu$ for every draw of the noise. This answer is the unique minimizer of $\E\,\|x_0-\varphi(c)\|^2$ over all functions $\varphi$, \ie the answer of a network that is trained by regression on the same demonstrations.
\end{proposition}

\begin{proposition}[Every step weighs]
\label{prop:fusion}
For every distribution of the demonstrations, the affine function of the draft that is closest in mean square to the answer $D_s(m_s,c)$ is
\begin{equation}
    \mu+G_s\,(m_s-\mu),\qquad G_s=P\,(P+R_s)^{-1}.
    \label{eq:step}
\end{equation}
For noise of equal variance $R_s$ in all directions, the gain along a principal direction of variance $P_u>0$ is $P_u/(P_u+R_s)$. It is $0$ at the first step, grows with every step, and is $1$ when no noise is left. The rest of the answer is uncorrelated with the draft and vanishes if data and noise are Gaussian.
\end{proposition}

The proofs (\cref{app:proofs}) use classical results on regression, linear estimators~\cite{kay}, and posterior samples~\cite{perceptiondistortion}. To our knowledge, what they state together about a WAM is new.
The same rule describes how humans combine an expectation $\mu$ of variance $P$ with an observation $m$ of variance $R$~\cite{koerding2004,ernst2002},
\begin{equation}
    \hat\mu=\mu+g\,(m-\mu),\qquad g=\frac{P}{P+R}.
    \label{eq:one}
\end{equation}
The gain $g$ gives the place on the spectrum: the experience dominates in intuition ($g=0$), the draft in prediction ($g=1$), and neither in fusion ($0<g<1$).
For an exact denoiser, the first answer is the best guess in the mean square, and the error rises to twice its value when no noise is left (\cref{prop:later}, \cref{app:proofs}). What planning adds is a \emph{decision}: where the demonstrations contain several ways to act, the later steps pick one.
This suggests a rule: act by intuition, and imagine further only where it makes no progress.

\begin{figure}[t]
\centering
\resizebox{\columnwidth}{!}{\input{fig/identity}}
\caption{\nIdentityCaption}
\label{fig:identity}
\end{figure}

\para{A test in existing networks.}
We test \cref{eq:step} in networks into which nobody has built it.
A standard denoiser~\cite{diffusionpolicy}, trained on the demonstrations of each suite with the usual loss, agrees with it closely: the \nLawOwnN{} gains of its steps lie on the curve with a median deviation of \nLawOwnDev{} (\cref{fig:identity}a; $R^2=\nLawOwnR$ with the spread of its own finished imaginations as $P$, and \nLawDemoR{} with the spread of unseen demonstrations). The linear part explains 72\% to 81\% of the variance of the answers, and the rest picks one of several ways to act (\cref{app:results}).
The same holds for three public WAMs, which we run unchanged on changed scenes that they have never seen ($R^2\geq\nLawNewRlo$, \cref{tab:law}), although their first step is learned poorly: two first answers to the same look differ by \nPubFirstLo{} to \nPubFirstHi\,mm.

\para{The formula as the skeleton of the denoiser.}
\method{} therefore does not learn this rule but is built on it,
\begin{equation}
    D_s(m_s,c)=\mu+G_s\,(m_s-\mu)+C_s^{1/2}f_\theta(m_s,s,c),
    \label{eq:denoiser}
\end{equation}
where $C_s=P-G_sP$ is the covariance of what the fusion leaves.
One transformer $f_\theta$, shared by all tasks, learns only this rest.
For the commands, $\mu$ and $P$ come from a memory that is trained by regression. By \cref{prop:first}, nothing is left for $f_\theta$ at the first step, and it is not called: intuition is the first step of the imagination \emph{by construction}, and every later step continues from it. Memory and $f_\theta$ are thus two terms of one denoiser, not two policies: $f_\theta$ never answers alone.
For the pictures, $\mu$ follows from the imagined motion of the hand; when the later steps run, one call of $f_\theta$ at the highest noise first completes it with what the present pictures show. On unseen demonstrations, these pictures have \nVisFa\% (fixed camera) and \nVisWa\% (wrist camera) of the error of an unchanged picture after 32 commands (\cref{fig:identity}b, \cref{app:results}).
The commands attend to the context, and the visual future attends to the context and to the commands, \ie $p(a,v\mid c)=p(a\mid c)\,p(v\mid a,c)$.
\method{} can thus act without the visual future, like Fast-WAM~\cite{fastwam}.

\subsection{Habit: The Intuition Memory}
\label{sec:memory}

A habit answers at once, and motor memories are linked to the contacts that a movement brings about~\cite{mcgarity2020}. The first design has both properties.

\para{Recall.}
The \emph{intuition memory} computes the first step of the imagination.
It is an ensemble of five multilayer perceptrons that read the look $\hat z$ of the scene (\cref{sec:expect}), the state $p$ of the hand, and the instruction $\ell$, and that return the mean and the variance of the next 32 commands.
The robot executes ten of these commands, \ie half a second of motion, before the next decision.
The ensemble is trained by heteroscedastic regression~\cite{betanll,deepensembles} on the demonstrations, so that its mean $\hat a$ approaches $\E[a\mid c]$, which is the answer of \cref{prop:first}. Its variance and the correlation of its errors on unseen demonstrations give the covariance $P$ of the commands in \cref{eq:denoiser}.
The memory is parametric and recalls a motion in \nMsRecall\,ms, without any search.

\para{A memory that moves with the object.}
A manipulation consists of free motions between a few \emph{contacts}, at which the hand takes, releases, or pushes something.
The ordered list of contacts of each task, with the usual place $\bar p_n$ and its variance $P_n$, is read from the demonstrations.
If the object of contact $n$ is displaced by $d_n$, the memory is asked at the hand position $p-F$, and the \emph{frame} $F$ equals $d_n$ when the hand arrives, so that the hand meets the object as practiced.
In general, let $h$ be a change of the world, \ie an order of the known contacts and a displacement of every object, and let $\mathcal T_h$ carry a practiced situation and its motion into the changed world. The memory then recalls
\begin{equation}
    \hat a=\mathcal T_{h}\;\mu\big(\mathcal T_{h}^{-1}c\big).
    \label{eq:moved}
\end{equation}

\begin{proposition}[Habit in a changed world]
\label{prop:frame}
Let the demonstrated commands depend on the hand and the object only through their relative position, and let the mean $\mu$ change by at most $L_\mu$ per unit of the hand position. If an object is displaced by $d$ and found at $\hat d$, the recalled commands differ from the mean of the demonstrator in the changed scene by at most $L_\mu\,\|\hat d-d\|$.
\end{proposition}

The moved memory also answers like the first step of a WAM for which demonstrations had been generated in every changed world~\cite{mimicgen,demogen} (\cref{app:proofs}), but it needs none of them.
The second design finds the change $h$.

\subsection{Weighing: Surprise Attribution}
\label{sec:expect}

People compare what they sense with what they expect, trust each source by its reliability, and infer why the two differ~\cite{koerding2004,koerding2007}. The second design does the same.

\para{Imagined look.}
A frozen image encoder~\cite{dinov2} and a small trained reader turn the picture of camera $k$ into a \emph{look} $z^k\in\mathbb{R}^{64}$, which is computed from 32 key points of the picture.
With every choice of commands, the robot also imagines how both cameras will look at the next decision, half a second ahead.
A forward model foresees the state $p$ of the hand (\cref{sec:depth}). From $p$, the number $q$ of objects that have been grasped and released so far, and the instruction $\ell$, a small network returns the \emph{imagined look} $\mu^k(p,q,\ell)$.
Trained by regression on the demonstrations, it gives a first step of the visual future (\cref{prop:first}).
We ask for it without the present pictures, because an imagination that starts from a disturbed picture would repeat the disturbance.
The difference $r^k=z^k-\mu^k$ is the \emph{surprise} of camera $k$.
We distinguish three cases, which can also coincide.

\para{The picture is disturbed: trust it less.}
A second small network predicts the usual variance $P^k(p,q,\ell)$ of the surprise.
A moved camera, another light, or a new texture adds a variance $R^k$ that the demonstrations never contained.
We estimate $R^k$ from all looks $i\le t$ of the episode,
\begin{equation}
    R^k=\arg\min_{R\ge0}\;\sum_{i\le t}\Big[\log(P^k_i+R)+\frac{\|r^k_i\|^2}{P^k_i+R}\Big]+\rho(R),
    \label{eq:noise}
\end{equation}
where $\|r\|^2$ is the mean square over the 64 numbers and the prior $\rho$ has the weight of two usual looks.
The look that the memory reads is given by \cref{eq:one},
\begin{equation}
    \hat z^k=\mu^k+g^k\,(z^k-\mu^k),\qquad g^k=\frac{P^k_t}{P^k_t+R^k}.
    \label{eq:look}
\end{equation}
For a moved camera, the \emph{trust} $g^k$ falls to a few percent, and the imagined look takes over.

\para{The world has changed: move the memory.}
If an object stands elsewhere, or if the instruction asks for another order of contacts, the picture is right, and the motion has to change.
The memory then recalls \cref{eq:moved} for the change
\begin{equation}
    \hat h=\arg\max_h\,p(z,\ell\mid h)\,p(h).
    \label{eq:least}
\end{equation}
The prior $p(h)$ falls with every part of the world that $h$ changes.
The model thus assumes the world as practiced until evidence pays for a change, and takes the \emph{smallest change of the memory that explains what it sees and reads}.

For the place of each contact, the model keeps one belief about the displacement,
\begin{equation}
    p(d)\;\propto\;\Big[(1-\omega)\,\mathcal N(d;0,P_n)+\frac{\omega}{A}\Big]\;\prod_j L_j(d).
    \label{eq:belief}
\end{equation}
The bracket is the prior of \cref{eq:least}: the object is where it was practiced, or anywhere on the table of area $A$.
Every factor $L_j$ is the likelihood ratio of one piece of evidence.
At the start, the \emph{fixed camera} looks over the whole table.
An object that has moved leaves two marks: its usual place no longer looks as practiced, and another place shows something new, whereas noise, darkness, or a new background make the whole picture look new.
Two small networks look for these marks (\cref{app:details}).
On the way, the \emph{wrist camera} compares each look with the usual appearance of the object at all displacements near it, and once the hand has reached an object, its place counts for every later contact at this object.
A moved camera displaces everything in the picture, including the robot's own hand, whose place is known. The networks therefore look for the hand as well, and the error at the hand tells a moved camera from a moved object.

An instruction that no demonstration has shown often asks for known contacts in a new order, such as the object of one task and the container of another.
The model strings known contacts together, says each string in the words of the known instructions, and takes the string that is closest to the instruction in the space of a frozen sentence encoder~\cite{cpack}, where every change against the demonstrations costs a constant factor (\cref{eq:order}, \cref{app:details}).

\para{Neither explains it: imagine further.}
In every other case, a pause longer than usual calls for the third design.

\begin{table*}[t]
\centering
\footnotesize
\setlength{\tabcolsep}{3.7pt}
\caption{\textbf{Comparison with nine public WAMs on changed scenes}, the same \nTasks{} tasks of LIBERO-Plus; all models run by us. \emph{Par.}: parameters without text encoders; \method{} has one reader and one memory per suite (parameters for one suite), and \emph{one model} has one of each for all 40 tasks. \emph{Steps}: denoising steps per decision, a fixed number for every public WAM. \emph{Time}: median per decision (RTX~4090). \emph{Only ours / only theirs}: solved by only one; $p$: exact sign test. LoopedWAM~\cite{loopedwam} is not Looped-WAM~\cite{loopedwamb}.}
\label{tab:main}
\begin{tabular}{@{}lccc@{\hspace{9pt}}ccccccc@{\hspace{9pt}}c@{\hspace{9pt}}cc@{}}
\toprule
& Par. & & Time & \multicolumn{7}{c}{Success rate for each kind of change} & & Only ours / & \\
\cmidrule(lr){5-11}
Method & (B) & Steps & (ms) & Backgr. & Camera & Wording & Light & Layout & Robot & Noise & All & only theirs & $p$ \\
\emph{Number of tasks} & & & & \emph{164} & \emph{242} & \emph{233} & \emph{173} & \emph{230} & \emph{234} & \emph{242} & \emph{1{,}518} & & \\
\midrule
LoopedWAM~\cite{loopedwam} & 0.71 & 10 & 493 & 47.6 & 66.1 & 62.2 & 90.2 & 79.1 & 62.0 & 68.2 & 67.9 & 468\,/\,10 & $<\!10^{-99}$ \\
Light-WAM~\cite{lightwam} & 1.99 & 1 & 99 & 49.4 & 84.7 & 67.4 & 89.0 & 77.4 & 33.8 & 85.5 & 69.9 & 438\,/\,10 & $<\!10^{-99}$ \\
RealtimeWAM~\cite{realtimewam} & 6.73 & 1 & 97 & 68.9 & 47.1 & 67.0 & 97.1 & 80.0 & 73.1 & 65.7 & 70.2 & 433\,/\,9 & $<\!10^{-99}$ \\
Fast-WAM~\cite{fastwam} & 6.73 & 10 & 468 & 70.7 & 52.5 & 83.7 & 94.8 & 80.0 & 81.2 & 70.7 & 75.6 & 354\,/\,12 & $1.4\!\times\!10^{-88}$ \\
GoWAM~\cite{gowam} & 6.73 & 10 & 616 & 72.0 & 49.2 & 96.1 & 93.6 & 83.9 & 76.9 & 80.2 & 78.4 & 312\,/\,13 & $1.7\!\times\!10^{-75}$ \\
Faster-WAM~\cite{fasterwam} & 5.73 & 10 & 70 & 62.8 & 84.7 & 93.1 & 91.9 & 83.9 & 72.6 & 90.5 & 83.4 & 234\,/\,11 & $1.4\!\times\!10^{-55}$ \\
Cosmos Policy~\cite{cosmospolicy} & 1.96 & 5 & 481 & 92.1 & 76.4 & 94.8 & 95.4 & 87.8 & 67.5 & 95.0 & 86.4 & 194\,/\,17 & $3\!\times\!10^{-39}$ \\
E2EWAM~\cite{e2ewam} & 1.63 & 20 & 1{,}040 & 96.3 & 94.2 & 88.4 & 98.8 & 89.1 & 53.4 & 99.2 & 87.8 & 175\,/\,19 & $9\!\times\!10^{-33}$ \\
UNITAS~\cite{unitas} & 1.69 & 10 & 1{,}313 & \textbf{98.8} & 93.0 & 89.3 & 98.8 & 89.1 & 96.6 & \textbf{100.0} & 94.8 & 66\,/\,16 & $2\!\times\!10^{-8}$ \\
\midrule
\rowcolor{rowours} \method{}, one model & \textbf{0.08} & 1 or 7 & 32 & 95.1 & \textbf{99.6} & \textbf{97.9} & 98.8 & 91.3 & \textbf{100.0} & 97.5 & 97.2 & & \\
\rowcolor{rowours} \method{} & \textbf{0.08} & 1 or 7 & \textbf{30} & \textbf{98.8} & 99.2 & \textbf{97.9} & \textbf{100.0} & \textbf{94.8} & \textbf{100.0} & 96.7 & \textbf{98.1} & & \\
\bottomrule
\end{tabular}

\end{table*}

\subsection{Planning: Imagination on Demand}
\label{sec:depth}

People plan only to a limited depth and leave the rest to habit~\cite{keramati2016}. The third design decides at every moment how far to imagine, from the foreseen outcome of the recalled motion and from the length of a pause.

\para{Foreseen outcome.}
A linear forward model predicts the next displacement of the hand from the last two displacements and the commands.
\method{} runs the recalled commands through this model up to the next contact, or up to the next decision if no contact is near, and obtains the place $y(a)$ that the hand will reach.

\para{Confidence.}
The demonstrations define which places are usual at this moment of the task.
We describe them by the mean $\mu_y$ and the covariance $P_y$ of the usual ways, and measure how usual the foreseen place is by its squared distance $\Delta^2=\|y(a)-\mu_y\|^2_{P_y^{-1}}$,
\begin{equation}
    T_\text{place}=\min\!\big(1,\;2\Pr[\chi^2_3\ge\Delta^2]\big).
    \label{eq:T}
\end{equation}
If the hand is not on a usual way to a grasp, there is nothing to compare with, and $T_\text{place}=1$: the confidence tells whether the experience objects, not how likely a success is.
The same question is asked about time: $T_\text{pause}$ follows in the same way from the share of the demonstrations whose longest pause is at least as long as the current one.
The confidence is $T=\min(T_\text{place},T_\text{pause})$.

\para{Intuition ($T>0.9$, or $T\ge0.1$ without a grasp ahead).}
The recalled commands are executed; the imagination ends.

\para{Fusion ($T\le0.9$ before a grasp).}
The recalled commands are combined with the usual place of the grasp ahead,
\begin{equation}
    a^*=\arg\min_a\;\|a-\hat a\|^2_{R_a^{-1}}+\big\|y(a)-\mu_y\big\|^2_{P_y^{-1}},
    \label{eq:fuse}
\end{equation}
where $R_a$ is the covariance of the errors that the memory makes on unseen demonstrations.
The usual outcome guides the first step as a goal guides a diffusion planner~\cite{diffuser}, but because $y(a)$ is linear in $a$, the solution has a closed form. It moves the foreseen place by the rule of \cref{eq:one}, with the usual place as the expectation and the recalled motion as the observation.

\para{Prediction ($T_\text{pause}<0.1$).}
The hand has been standing still for longer than in 95\% of the demonstrations.
Here a decision is needed: the mean of waiting and moving can keep the hand where it is (idling~\cite{idling}).
The imagination continues with the later steps of \cref{eq:denoiser}, with a widened covariance of the memory, so that the denoiser may leave the recalled motion (\cref{app:details}).
After \nLater{} steps, it returns the commands and the pictures that both cameras will see (\cref{fig:imagine}).
The next decisions do the same until $T_\text{pause}>0.9$ again.

\subsection{Training}
\label{sec:training}

\method{} learns only from the demonstrations of the standard scenes and from pictures recombined from them, first by regression and then by denoising.
At the first noise level, the denoising loss is the regression of \cref{prop:first}, which trains the memory and the imagined looks together with their variances.
At all further levels, it trains $f_\theta$.
The networks that find the contacts are trained on recombined pictures: the objects, cut out with a public segmentation model~\cite{sam2}, are put at other places or repainted, and noise, darkness, and blur are added.
No scene of LIBERO-Plus or LIBERO-PRO, no rollout, and no reward enters the training. The constants (\cref{tab:const}) were chosen on development tasks, among them 2{,}997 tasks of LIBERO-Plus outside the test sample (\cref{app:protocol}), and are the same for all suites.
Two routines complete the controller: after an empty grasp, the hand rises and looks again, and from an unfamiliar start pose, it first moves to a familiar one.

\section{Experiments}
\label{sec:experiments}

\subsection{Setup}
\label{sec:setup}

\para{Benchmarks.}
All training demonstrations come from the standard scenes of the benchmarks.
\textbf{LIBERO}~\cite{libero} contains four suites of ten tasks (Spatial, Object, Goal, and LIBERO-10) with 50 demonstrations and 50 start states per task, \ie 2{,}000 episodes.
\textbf{LIBERO-Plus}~\cite{liberoplus} changes the background, the camera, the wording, the light, the layout of the objects, the start pose of the robot, or the noise of the sensors.
\method{} is run on all of its 10{,}030 changed tasks, and all methods are compared on a random sample of \nTasks{} of them (15\% of every suite and kind of change).
\nProBench{}
\textbf{RoboTwin~2.0}~\cite{robotwin} contains 50 tasks for two arms with randomized scenes.

\para{Protocol.}
We run nine public WAMs ourselves on LIBERO and LIBERO-Plus, with their released checkpoints and settings (\cref{tab:base}) and the same tasks, start states, and step limits for all. \method{} also knows the standard pose of the fixed camera and the contacts of the demonstrations, and \cref{tab:ablation} therefore includes a standard denoiser behind the same front end. On LIBERO-PRO, whose test episodes are fixed by the benchmark, we compare with published results.
Two methods are compared by the exact two-sided sign test on the tasks that only one of them solves (significant: $p<0.05$). For \cref{tab:main}, a test over the 40 tasks of LIBERO agrees (\cref{app:protocol}).

\begin{figure*}[t]
\centering
\resizebox{\textwidth}{!}{\input{fig/results9}}
\caption{\nResultsCaption}
\label{fig:results}
\end{figure*}

\subsection{Comparison on Changed Scenes}
\label{sec:compare}

\method{} succeeds on \nOurs\% of the changed tasks and the nine public WAMs on \nMinOther\% to \nMaxOther\% (\cref{tab:main}).
The difference is significant for each of them; against the strongest, \nBestName, \nWinB{} tasks are solved only by \method{} and \nLossB{} only by \nBestName{} ($p=\nPall$).
\nKindText{}
\method{} is also the fastest in our measurements: its median decision takes \nMsOurs\,ms, and the public WAMs, which spend a fixed number of steps on every decision, need \nMsMinOther{} to \nMsMaxOther\,ms with their released code (\cref{app:protocol}).
\nSeedText{}

On all 10{,}030 tasks of LIBERO-Plus, \method{} succeeds on \nFull\% (\cref{tab:full}), and on \nFullNew\% of the \nFullNewN{} tasks outside the development tasks.
The highest published totals that we found for models that act alone are 94.8\% (Phoenix~\cite{phoenixwam}, pretrained on 39{,}306 hours) and, as a mean over the kinds of change after training on LIBERO-Plus, 95.9\% (Awomo-0.5I~\cite{awomo}); systems steered by a language model report 96.5\% and 98.3\%~\cite{kairos32,interactvla} (\cref{tab:reported}).
WAMs of adaptive depth report less: PAD-WAM 73.7\% with 480.7\,ms per decision on the same type of GPU~\cite{padwam}, and Looped-WAM 71.5\%~\cite{loopedwamb}.
On the standard scenes, all models are close to the ceiling, the public WAMs with \nStdLo\% to \nStdHi\% and \method{} with \nHomeOurs\%.
One model for all 40 tasks solves \nOne\% of the sample, significantly more than every public WAM.

\subsection{Moved Objects, New Tasks, and Two Arms}
\label{sec:moved}

\nProBlock{}

\para{Displaced objects.}
We test the moved memory (\cref{prop:frame}) in \nFarN{} scenes of our own with one or two objects 12 to 40\,cm away from their usual places.
\method{} succeeds in \nFarNew\% of them and the four strongest public WAMs of \cref{tab:main} in \nFarPubC\% to \nFarPubE\%.
\nQuartText{}
If the displaced objects are also turned by 30$^\circ$ to 180$^\circ$, \method{} solves \nTurnFarOurs\% of \nTurnFarN{} further scenes and three of these WAMs \nTurnFarPubLo\% to \nTurnFarPubHi\% (\cref{fig:results}c, \cref{tab:turned}).

\para{Two arms.}
On RoboTwin~2.0, \method{} controls two arms with 14 joints and runs only its first step (\cref{app:details}).
Trained on 50 clean demonstrations per task, it succeeds on \nRtClean\% of the clean and \nRtRandom\% of the randomized scenes (5{,}000 episodes each; published values in \cref{app:protocol}).

\subsection{Role of Each Design}
\label{sec:ablation}

\begin{table}[t]
\centering
\scriptsize
\setlength{\tabcolsep}{2.4pt}
\caption{\textbf{Role of each design.} Success rate (\%) on the \nTasks{} tasks of LIBERO-Plus (\emph{Plus}), our \nFarN{} scenes with displaced objects (\emph{Displ.}), and both (\emph{All}). \emph{Lost\,/\,gained}: solved only by the complete model\,/\,the variant; $p$: exact sign test.}
\label{tab:ablation}
\resizebox{\columnwidth}{!}{%
\begin{tabular}{@{}llccccc@{}}
\toprule
\multicolumn{2}{@{}l}{Variant} & Plus & Displ. & All & Lost\,/\,gained & $p$ \\
\midrule
\rowcolor{rowours} \multicolumn{2}{@{}l}{complete model} & \textbf{98.1} & \textbf{76.9} & \textbf{94.8} & & \\
\midrule
\emph{Habit} & memory does not move & 97.8 & 10.7 & 84.2 & 202\,/\,11 & $1.3\!\times\!10^{-46}$ \\
\addlinespace[1.5pt]
\emph{Weighing} & pictures always trusted ($g^k=1$) & 85.9 & 32.0 & 77.5 & 322\,/\,11 & $1.4\!\times\!10^{-80}$ \\
 & pictures never trusted ($g^k=0$) & 94.7 & 75.4 & 91.7 & 72\,/\,17 & $3\!\times\!10^{-9}$ \\
\addlinespace[1.5pt]
\emph{Planning} & no foresight, no fusion & 96.5 & 67.6 & 92.0 & 62\,/\,12 & $3\!\times\!10^{-9}$ \\
 & all steps always & 89.8 & 61.6 & 85.4 & 187\,/\,18 & $1.3\!\times\!10^{-36}$ \\
\midrule
\multicolumn{2}{@{}l}{memory alone} & 74.4 & 5.3 & 63.6 & 573\,/\,13 & $<\!10^{-99}$ \\
\multicolumn{2}{@{}l}{standard denoiser, same front end} & 86.6 & 61.6 & 82.7 & 239\,/\,21 & $5\!\times\!10^{-48}$ \\
\multicolumn{2}{@{}l}{the two routines left out} & 94.0 & 75.4 & 91.1 & 67\,/\,1 & $5\!\times\!10^{-19}$ \\
\bottomrule
\end{tabular}}
\end{table}

\nAblationText{}

\begin{figure}[t]
\centering
\resizebox{\columnwidth}{!}{\begin{tikzpicture}[x=1cm,y=1cm]
\node[font=\fontsize{7.8}{9}\selectfont\bfseries, text=cInk, anchor=south west, inner sep=0pt] at (-0.550,2.620) {(a) Weighing};
\draw[cGrid, line width=0.35pt] (0.000,0.000) -- (4.100,0.000);
\node[font=\fontsize{7}{8}\selectfont, text=cTxt, anchor=east, inner sep=1.5pt] at (-0.040,0.000) {0};
\draw[cGrid, line width=0.35pt] (0.000,0.625) -- (4.100,0.625);
\node[font=\fontsize{7}{8}\selectfont, text=cTxt, anchor=east, inner sep=1.5pt] at (-0.040,0.625) {0.25};
\draw[cGrid, line width=0.35pt] (0.000,1.250) -- (4.100,1.250);
\node[font=\fontsize{7}{8}\selectfont, text=cTxt, anchor=east, inner sep=1.5pt] at (-0.040,1.250) {0.5};
\draw[cGrid, line width=0.35pt] (0.000,1.875) -- (4.100,1.875);
\node[font=\fontsize{7}{8}\selectfont, text=cTxt, anchor=east, inner sep=1.5pt] at (-0.040,1.875) {0.75};
\draw[cGrid, line width=0.35pt] (0.000,2.500) -- (4.100,2.500);
\node[font=\fontsize{7}{8}\selectfont, text=cTxt, anchor=east, inner sep=1.5pt] at (-0.040,2.500) {1};
\draw[cAxis, line width=0.6pt] (0.000,0.000) -- (4.100,0.000);
\node[font=\fontsize{7}{8}\selectfont, text=cTxt, anchor=north, inner sep=1.5pt, align=center] at (0.167,-0.060) {1};
\node[font=\fontsize{7}{8}\selectfont, text=cTxt, anchor=north, inner sep=1.5pt, align=center] at (1.422,-0.060) {4};
\node[font=\fontsize{7}{8}\selectfont, text=cTxt, anchor=north, inner sep=1.5pt, align=center] at (2.678,-0.060) {7};
\node[font=\fontsize{7}{8}\selectfont, text=cTxt, anchor=north, inner sep=1.5pt, align=center] at (3.933,-0.060) {10};
\node[font=\fontsize{7}{8}\selectfont, text=cInk, anchor=north, inner sep=1pt] at (2.050,-0.330) {degree of the blur};
\node[font=\fontsize{7}{8}\selectfont, text=cInk, rotate=90, anchor=south, inner sep=1pt] at (-0.500,1.250) {trust $g^k$};
\fill[cSee!18] (0.167,1.880) -- (0.586,1.700) -- (1.004,1.238) -- (1.422,0.925) -- (1.841,0.658) -- (2.259,0.411) -- (2.678,0.233) -- (3.096,0.166) -- (3.514,0.182) -- (3.933,0.190) -- (3.933,0.050) -- (3.514,0.065) -- (3.096,0.082) -- (2.678,0.099) -- (2.259,0.135) -- (1.841,0.176) -- (1.422,0.387) -- (1.004,0.273) -- (0.586,0.964) -- (0.167,1.133) -- cycle;
\draw[cWri, line width=1.3pt, line join=round, line cap=round] (0.167,2.277) -- (0.586,2.241) -- (1.004,2.218) -- (1.422,2.190) -- (1.841,2.159) -- (2.259,2.148) -- (2.678,2.134) -- (3.096,2.123) -- (3.514,2.157) -- (3.933,2.124);
\fill[white] (0.167,2.277) circle (0.065);\fill[cWri] (0.167,2.277) circle (0.040);
\fill[white] (0.586,2.241) circle (0.065);\fill[cWri] (0.586,2.241) circle (0.040);
\fill[white] (1.004,2.218) circle (0.065);\fill[cWri] (1.004,2.218) circle (0.040);
\fill[white] (1.422,2.190) circle (0.065);\fill[cWri] (1.422,2.190) circle (0.040);
\fill[white] (1.841,2.159) circle (0.065);\fill[cWri] (1.841,2.159) circle (0.040);
\fill[white] (2.259,2.148) circle (0.065);\fill[cWri] (2.259,2.148) circle (0.040);
\fill[white] (2.678,2.134) circle (0.065);\fill[cWri] (2.678,2.134) circle (0.040);
\fill[white] (3.096,2.123) circle (0.065);\fill[cWri] (3.096,2.123) circle (0.040);
\fill[white] (3.514,2.157) circle (0.065);\fill[cWri] (3.514,2.157) circle (0.040);
\fill[white] (3.933,2.124) circle (0.065);\fill[cWri] (3.933,2.124) circle (0.040);
\draw[cSee, line width=1.5pt, line join=round, line cap=round] (0.167,1.457) -- (0.586,1.386) -- (1.004,0.804) -- (1.422,0.638) -- (1.841,0.352) -- (2.259,0.235) -- (2.678,0.142) -- (3.096,0.121) -- (3.514,0.106) -- (3.933,0.092);
\fill[white] (0.167,1.457) circle (0.075);\fill[cSee] (0.167,1.457) circle (0.050);
\fill[white] (0.586,1.386) circle (0.075);\fill[cSee] (0.586,1.386) circle (0.050);
\fill[white] (1.004,0.804) circle (0.075);\fill[cSee] (1.004,0.804) circle (0.050);
\fill[white] (1.422,0.638) circle (0.075);\fill[cSee] (1.422,0.638) circle (0.050);
\fill[white] (1.841,0.352) circle (0.075);\fill[cSee] (1.841,0.352) circle (0.050);
\fill[white] (2.259,0.235) circle (0.075);\fill[cSee] (2.259,0.235) circle (0.050);
\fill[white] (2.678,0.142) circle (0.075);\fill[cSee] (2.678,0.142) circle (0.050);
\fill[white] (3.096,0.121) circle (0.075);\fill[cSee] (3.096,0.121) circle (0.050);
\fill[white] (3.514,0.106) circle (0.075);\fill[cSee] (3.514,0.106) circle (0.050);
\fill[white] (3.933,0.092) circle (0.075);\fill[cSee] (3.933,0.092) circle (0.050);
\node[font=\fontsize{7}{8}\selectfont, text=cWri!85!black, anchor=east, inner sep=1pt] at (4.100,1.850) {wrist camera,};
\node[font=\fontsize{7}{8}\selectfont, text=cWri!85!black, anchor=east, inner sep=1pt] at (4.100,1.550) {not blurred};
\node[font=\fontsize{7}{8}\selectfont, text=cSee, anchor=west, inner sep=1pt] at (1.673,1.000) {fixed camera, blurred};
\node[font=\fontsize{7.8}{9}\selectfont\bfseries, text=cInk, anchor=south west, inner sep=0pt] at (4.750,2.620) {(b) Planning};
\draw[cGrid, line width=0.35pt] (5.300,0.000) -- (8.300,0.000);
\node[font=\fontsize{7}{8}\selectfont, text=cTxt, anchor=east, inner sep=1.5pt] at (5.260,0.000) {0};
\draw[cGrid, line width=0.35pt] (5.300,1.250) -- (8.300,1.250);
\node[font=\fontsize{7}{8}\selectfont, text=cTxt, anchor=east, inner sep=1.5pt] at (5.260,1.250) {50};
\draw[cGrid, line width=0.35pt] (5.300,2.500) -- (8.300,2.500);
\node[font=\fontsize{7}{8}\selectfont, text=cTxt, anchor=east, inner sep=1.5pt] at (5.260,2.500) {100};
\draw[cAxis, line width=0.6pt] (5.300,0.000) -- (8.300,0.000);
\node[font=\fontsize{7}{8}\selectfont, text=cInk, rotate=90, anchor=south, inner sep=1pt] at (4.830,1.250) {decisions (\%)};
\fill[cMem] (5.520,0.000) rectangle (6.080,1.985);
\node[font=\fontsize{7}{8}\selectfont, text=white, inner sep=0pt] at (5.800,0.992) {79};
\fill[cFus] (5.520,1.997) rectangle (6.080,2.441);
\node[font=\fontsize{7}{8}\selectfont, text=white, inner sep=0pt] at (5.800,2.213) {18};
\fill[cIma] (5.520,2.453) rectangle (6.080,2.486);
\fill[cTxt!30] (5.520,2.498) rectangle (6.080,2.500);
\node[font=\fontsize{7}{8}\selectfont, text=cTxt, anchor=north, inner sep=1.5pt] at (5.800,-.03) {standard};
\fill[cMem] (6.520,0.000) rectangle (7.080,1.931);
\node[font=\fontsize{7}{8}\selectfont, text=white, inner sep=0pt] at (6.800,0.965) {77};
\fill[cFus] (6.520,1.943) rectangle (7.080,2.381);
\node[font=\fontsize{7}{8}\selectfont, text=white, inner sep=0pt] at (6.800,2.156) {18};
\fill[cIma] (6.520,2.393) rectangle (7.080,2.420);
\fill[cTxt!30] (6.520,2.432) rectangle (7.080,2.500);
\node[font=\fontsize{7}{8}\selectfont, text=cTxt, anchor=north, inner sep=1.5pt] at (6.800,-.03) {changed};
\fill[cMem] (7.520,0.000) rectangle (8.080,1.479);
\node[font=\fontsize{7}{8}\selectfont, text=white, inner sep=0pt] at (7.800,0.739) {59};
\fill[cFus] (7.520,1.491) rectangle (8.080,1.929);
\node[font=\fontsize{7}{8}\selectfont, text=white, inner sep=0pt] at (7.800,1.704) {18};
\fill[cIma] (7.520,1.941) rectangle (8.080,2.389);
\node[font=\fontsize{7}{8}\selectfont, text=white, inner sep=0pt] at (7.800,2.159) {18};
\fill[cTxt!30] (7.520,2.401) rectangle (8.080,2.500);
\node[font=\fontsize{7}{8}\selectfont, text=cTxt, anchor=north, inner sep=1.5pt] at (7.800,-.03) {displaced};
\fill[cMem] (3.850,-0.925) rectangle ++(.13,.13); \node[font=\fontsize{7}{8}\selectfont, text=cInk, anchor=west, inner sep=1.5pt] at (3.990,-0.860) {\strut first step};
\fill[cFus] (5.200,-0.925) rectangle ++(.13,.13); \node[font=\fontsize{7}{8}\selectfont, text=cInk, anchor=west, inner sep=1.5pt] at (5.340,-0.860) {\strut fusion};
\fill[cIma] (6.220,-0.925) rectangle ++(.13,.13); \node[font=\fontsize{7}{8}\selectfont, text=cInk, anchor=west, inner sep=1.5pt] at (6.360,-0.860) {\strut later steps};
\fill[cTxt!30] (7.520,-0.925) rectangle ++(.13,.13); \node[font=\fontsize{7}{8}\selectfont, text=cInk, anchor=west, inner sep=1.5pt] at (7.660,-0.860) {\strut other};
\end{tikzpicture}}
\caption{\nHumanCaption}
\label{fig:human}
\end{figure}

\subsection{Does It Weigh and Plan as the Brain Does?}
\label{sec:human}
\label{sec:why}
\label{sec:speed}

\nHumanText{}

\section{Conclusion}
\label{sec:conclusion}

Habit and planning are often built as two systems, but a WAM contains both.
Intuition is the first step of its imagination, a finished prediction the last, and each step weighs experience against draft as human perception does.
\method{} carries this over to a robot: it recalls as a rule, asks what a surprise means, and imagines further only where experience makes no progress.
It solves more changed scenes than nine public WAMs and decides in \nMsOurs\,ms.

\para{Scope.}
All results come from simulation with known objects. The memory moves with an object but does not turn (\cref{tab:turned}). Next are unseen objects and a real robot.

{
    \small
    \bibliographystyle{ieeenat_fullname}
    \bibliography{main}
}

\appendix
\section{Proofs}
\label{app:proofs}

\para{The draft of common schedules.}
The input of every common denoiser can be written as a draft $m_s=x_0+\varepsilon_s$.
For the schedule of diffusion models, $x_s=\sqrt{\bar\alpha_s}\,x_0+\sqrt{1-\bar\alpha_s}\,\varepsilon$ with standard normal noise $\varepsilon$, it is $m_s=x_s/\sqrt{\bar\alpha_s}$ with $R_s=I(1-\bar\alpha_s)/\bar\alpha_s$.
For flow matching~\cite{flowmatching} with $x_\sigma=(1-\sigma)\,x_0+\sigma\varepsilon$, it is $m=x_\sigma/(1-\sigma)$ with $R=I\sigma^2/(1-\sigma)^2$, and the answer is $x_\sigma-\sigma w$ with the velocity $w=\E[\varepsilon-x_0\mid x_\sigma,c]$.

\para{Proof of \cref{prop:first}.}
If $m_S$ carries no information about $x_0$, then $D_S(m_S,c)=\E[x_0\mid m_S,c]=\E[x_0\mid c]$ for every draw of $m_S$.
With $\mu=\E[x_0\mid c]$ and any function $\varphi$ of $c$ with finite second moment,
\begin{equation}
\E\|x_0-\varphi(c)\|^2=\E\|x_0-\mu\|^2+\E\|\mu-\varphi(c)\|^2,
\end{equation}
because the cross term vanishes when the expectation is first taken for given $c$.
The second term is zero only for $\varphi(c)=\mu$ (almost surely).
$\square$
The proposition makes no assumption about the network or the sampler. For flow matching, one full Euler step from pure noise returns $\varepsilon-\E[\varepsilon-x_0\mid\varepsilon,c]=\E[x_0\mid c]$.

\para{Finite noise.}
In a common schedule (squared cosine, 100 levels), $\bar\alpha_S=2.4\times10^{-7}$ is not exactly zero, but the first answer depends on the draw of the noise only in the order $\sqrt{\bar\alpha_S}\approx5\times10^{-4}$ of the normalized commands.
The network is the larger source of error. If it predicts the noise, its first answer is $(x_S-\sqrt{1-\bar\alpha_S}\,\hat\varepsilon)/\sqrt{\bar\alpha_S}$, and an error of $\hat\varepsilon$ is multiplied by $\sqrt{1-\bar\alpha_S}/\sqrt{\bar\alpha_S}\approx2{,}000$.
This is why the first step of \method{} is trained by regression.

\para{Proof of \cref{prop:fusion}.}
All moments are taken for given $c$.
The draft is $m_s=x_0+\varepsilon_s$ with noise $\varepsilon_s$ of mean zero and covariance $R_s$ that is independent of $x_0$, so that $\E[m_s]=\mu$ and $\operatorname{Cov}(m_s)=P+R_s$.
By the tower rule, $\E[D_s]=\mu$ and
\begin{equation}
\begin{aligned}
\operatorname{Cov}(D_s,m_s)&=\E\big[\E[x_0-\mu\mid m_s]\,(m_s-\mu)^\top\big]\\
&=\E\big[(x_0-\mu)(m_s-\mu)^\top\big]=P .
\end{aligned}
\end{equation}
The affine function of $m_s$ that is closest to $D_s$ in mean square is $\mu+\operatorname{Cov}(D_s,m_s)\operatorname{Cov}(m_s)^{-1}(m_s-\mu)$, which is \cref{eq:step}, and its residual is uncorrelated with $m_s$.
If $R_s$ stands for $R_sI$, $P$ and $(P+R_sI)^{-1}$ have the same eigenvectors, so that the gain along an eigenvector of $P$ with eigenvalue $P_u>0$ is $P_u/(P_u+R_s)$, which rises from 0 to 1 while $R_s$ falls from $\infty$ to 0.
If $x_0$ and $\varepsilon_s$ are normally distributed, $\E[x_0\mid m_s]$ is itself affine, and the residual is zero.
$\square$

No assumption is made about the shape of the distribution, because only its first two moments enter.
For any direction $u$, the same argument gives the slope $P_u/(P_u+R_s)$ of $u^\top D_s$ on $u^\top m_s$ with $P_u=u^\top Pu$.
The slope that is pooled over several situations has the same form, with the mean of $P_u$ over the situations.

\para{The denoiser of \cref{eq:denoiser}.}
The error $x_0-\mu-G_s(m_s-\mu)$ that the fusion leaves has the covariance $C_s=P-G_sP$ for every distribution of the demonstrations.
Measured in units of $C_s^{1/2}$, the target of $f_\theta$ therefore has unit covariance at every noise level, which extends a common scaling of diffusion networks~\cite{edm} to a mean and a covariance that depend on the situation.
For Gaussian data, $f_\theta=0$ is already the exact denoiser. In general, $f_\theta$ adds what the first two moments do not describe, such as the choice between two ways.
We write $P=\Sigma U\Lambda U^\top\Sigma$, where the diagonal matrix $\Sigma$ holds the spread of every number and $U\Lambda U^\top$ the correlation of the errors, and use noise of covariance $R_s=s^2\Sigma^2$.
The gain along a column of $\Sigma U$ is then the number $\lambda/(\lambda+s^2)$, so that one rotation by $U$ gives all terms of \cref{eq:denoiser}.

\para{The error of the later steps.}
The later steps choose among the demonstrated ways, and this choice has a price in the mean square.
\begin{proposition}[Later steps decide]
\label{prop:later}
Let $m_s$ be distributed like a demonstration with noise of level $s$, let $\hat x_s=D_s(m_s,c)$, and let $x_0'$ be an independent demonstration for the same context. With the spread $\V=\operatorname{tr}P$ and the uncertainty $\V_s=\E[\|x_0-\hat x_s\|^2\mid c]$ left at level $s$,
\begin{equation}
    \E\big[\|\hat x_s-x_0'\|^2\mid c\big] = 2\,\V-\V_s .
    \label{eq:later}
\end{equation}
The error is smallest after the first step, where it equals $\V$, and it rises monotonically to $2\,\V$ when no noise is left.
\end{proposition}

\para{Proof of \cref{prop:later}.}
Given $c$, the answer $\hat x_s=D_s(m_s,c)$ depends only on the draws of the sampler and is independent of $x_0'$.
Since $m_s$ is distributed like a demonstration with noise, $\E[\hat x_s\mid c]=\E[\E[x_0\mid m_s,c]\mid c]=\E[x_0\mid c]$, which is also the mean of $x_0'$.
Two independent variables with the same mean satisfy
\begin{equation}
\E\big[\|\hat x_s-x_0'\|^2\mid c\big]=\E\big[\|\hat x_s-\E[x_0\mid c]\|^2\mid c\big]+\V .
\end{equation}
The law of total variance, applied to $x_0$ and $m_s$ for given $c$, states
\begin{equation}
\V=\V_s+\E\big[\|D_s(m_s,c)-\E[x_0\mid c]\|^2\mid c\big],
\end{equation}
because $D_s(m_s,c)$ is the mean of $x_0$ for given $m_s$ and $\V_s$ is the mean of its conditional variance.
The last term therefore equals $\V-\V_s$, and inserting it above gives $2\V-\V_s$, which is \cref{eq:later}.
For $s>s'$, $m_s$ is obtained from $m_{s'}$ by adding noise, so that $m_{s'}$ tells at least as much about $x_0$ as $m_s$ and $\V_{s'}\le \V_s$.
At the first step $\V_S=\V$ by \cref{prop:first}, and without noise $\V_0=0$.
The error therefore rises monotonically from $\V$ to $2\V$.
$\square$
The end point $2\V$ is the known error of a sample from the posterior~\cite{perceptiondistortion}.

\para{An example.}
Let one half of the demonstrations pass an obstacle on the left ($x_0=-1$) and the other half on the right ($x_0=+1$).
The first answer is $0$ and has the error $\V=1$.
The finished sample is $-1$ or $+1$ and has the error $\tfrac12\cdot0+\tfrac12\cdot4=2$.
The first answer is closer to the demonstrations, but it leads into the obstacle, and only the later steps give a way that can be taken.
If all demonstrations pass on the same side, the first answer is already such a way, and the later steps add only spread.

\para{The first step in a changed world.}
Let the demonstrations of every changed world $h$ be the practiced ones, carried by $\mathcal T_h$. Then the first step of a WAM that has practiced in all these worlds returns the commands $\E[\mathcal T_h\,\mu(\mathcal T_h^{-1}c)\mid c]$, and thus the recalled motion of \cref{eq:moved} as soon as the evidence singles out one change.
The statement is about the commands $a$, and $\mu$ denotes their mean.
Given $h$, the pair of commands and situation in the changed world is the image of a practiced pair under $\mathcal T_h$.
A change acts on the commands by a displacement and by the order of their parts, \ie by an affine map, which commutes with the mean, so that $\E[a\mid c,h]=\mathcal T_h\,\mu(\mathcal T_h^{-1}c)$.
By \cref{prop:first}, the first step of a WAM trained in all these worlds returns $\E[a\mid c]$, and by the tower rule
\begin{equation}
\E[a\mid c]=\sum_h p(h\mid c)\;\mathcal T_h\,\mu(\mathcal T_h^{-1}c),
\end{equation}
with an integral over the displacements in place of the sum.
If $p(h\mid c)$ is concentrated in one change, only its term remains.
\Cref{eq:least} looks for this change with the evidence of the look and the instruction, $p(h\mid z,\ell)\propto p(z,\ell\mid h)\,p(h)$. The position of the hand is not counted as evidence, since the model has brought it about itself.

\para{Proof of \cref{prop:frame}.}
Place the origin at the practiced position of the object.
By assumption, the mean of the demonstrated commands at the hand position $p$ with the object at $o$ is a function $\psi(p-o)$ of the relative position alone, so that $\mu(p)=\psi(p)$ for the practiced arrangement.
After a displacement by $d$, the mean of the demonstrator is $\psi(p-d)$.
The model asks its memory at $p-\hat d$ and recalls $\psi(p-\hat d)$. Under the assumption, the look $\hat z$ adds nothing to the relative position and is left out here.
The commands are displacements and rotations of the hand, which a translation of the frame does not change, so that the recalled commands can be executed as they are.
With the constant $L_\mu$ of $\psi$,
\begin{equation}
\|\psi(p-\hat d)-\psi(p-d)\|\le L_\mu\,\|\hat d-d\| ,
\end{equation}
and $\|d\|$ does not enter.
$\square$
A memory that stays where it was learned has $\hat d=0$, and its bound $L_\mu\,\|d\|$ grows with the distance.
The statement covers displacements. A rotated object, an object of another shape, or a motion that must go around another object is not covered.

\para{The combination of \cref{eq:one}.}
If $\mu$ and $m$ are unbiased with independent errors of variance $P$ and $R$, then $\mu+g(m-\mu)$ is unbiased with variance $(1-g)^2P+g^2R$.
Its derivative $-2(1-g)P+2gR$ is zero for $g=P/(P+R)$, and the variance is then $PR/(P+R)\le\min(P,R)$.

\para{The fusion of \cref{eq:fuse}.}
Let $y(a)=y_0+Ba$.
The minimizer of \cref{eq:fuse} is $a^*=\hat a+K(\mu_y-y(\hat a))$ with $K=R_aB^\top(BR_aB^\top+P_y)^{-1}$, and the place that the fused commands lead to is
\begin{equation}
y(a^*)=\mu_y+P_y\,(P_y+R_y)^{-1}\big(y(\hat a)-\mu_y\big)
\end{equation}
with $R_y=BR_aB^\top$.
This is \cref{eq:one} in matrix form, with the usual place $\mu_y$ as the expectation and the place $y(\hat a)$ of the recalled motion as the observation.
It is also a denoising step whose answer is guided toward the usual outcome: with $p(a\mid c)=\mathcal N(\hat a,R_a)$ and the likelihood $\mathcal N(\mu_y;\,y(a),P_y)$ of the outcome, $a^*$ is the posterior mean.

\para{Where the rule is used.}
\Cref{tab:rule} lists the five places at which \method{} uses \cref{eq:one}. The expectation always comes from the demonstrations and the observation from the present moment.

\begin{table}[t]
\centering
\scriptsize
\setlength{\tabcolsep}{2.6pt}
\caption{\textbf{One rule, five uses.} Every line weighs an expectation $\mu$ against an observation $m$ by their variances $P$ and $R$; for Gaussian beliefs, the result is $\mu+g\,(m-\mu)$ with $g=P/(P+R)$.}
\label{tab:rule}
\begin{tabular}{@{}>{\raggedright\arraybackslash}p{.17\linewidth}>{\raggedright\arraybackslash}p{.19\linewidth}>{\raggedright\arraybackslash}p{.19\linewidth}>{\raggedright\arraybackslash}p{.175\linewidth}>{\raggedright\arraybackslash}p{.175\linewidth}@{}}
\toprule
 & expectation $\mu$ & observation $m$ & variance $P$ & variance $R$ \\
\midrule
denoising step (\cref{eq:step}) & mean of the demonstrated futures & current draft & spread of these futures & noise of the draft \\
look of a camera (\cref{eq:look}) & imagined look & look as seen & usual surprise & disturbance of the picture \\
state of the hand & foreseen state & measured state & error of the forward model & close to zero \\
place of a contact (\cref{eq:belief}) & practiced place & place that is seen or reached & usual spread of the place & error of the look or of the contact \\
foreseen place (\cref{eq:fuse}) & usual place of the hand & place of the recalled motion & usual spread of the place & error of the memory \\
\bottomrule
\end{tabular}
\end{table}

\section{Details of \method{}}
\label{app:details}

\Cref{alg:method} summarizes one decision, and \cref{tab:const} lists the constants, which are the same for all suites.

\begin{algorithm}[t]
\caption{One decision of \method{}}
\label{alg:method}
\small
\begin{algorithmic}[1]
\Require pictures, hand state $p$, grasps so far $q$, instruction $\ell$
\If{first decision}
  \State $\hat\pi\gets$ \cref{eq:order} \Comment{order of the contacts}
  \State $p(d_n)\gets$ \cref{eq:belief} with the look of the fixed camera, for every contact $n$ of $\hat\pi$
\EndIf
\State $z^k\gets$ look of camera $k$; $\mu^k,P^k\gets$ look imagined for the hand at $p$, usual surprise
\State $R^k\gets$ \cref{eq:noise} over this episode; $g^k\gets P^k/(P^k+R^k)$
\State $\hat z^k\gets\mu^k+g^k(z^k-\mu^k)$ \Comment{the picture is weighed}
\State $p(d_n)\gets p(d_n)\,L(d_n)$ with the look of the wrist camera or a finished contact
\State $F\gets$ \cref{eq:frame}, corrected by the foreseen place of a release
\State $\hat a,P\gets$ memory$(\hat z,p-F,\ell_{\hat\pi})$ \Comment{intuition: the first step}
\State $y(\hat a)\gets$ forward model; $T\gets\min(T_\text{place},T_\text{pause})$
\If{$T_\text{pause}<0.1$, until $T_\text{pause}>0.9$ again}
  \State $a\gets$ later steps (\cref{eq:sampler}), from $\hat a$ and $P$ \Comment{prediction}
\ElsIf{$T\le0.9$ and a grasp is ahead}
  \State $a\gets$ \cref{eq:fuse} \Comment{fusion}
\Else
  \State $a\gets\hat a$
\EndIf
\State execute the first ten commands of $a$
\State $p'\gets$ forward model$(p,a)$; imagine the look at $p'$ \Comment{corrected once $p$ is measured}
\end{algorithmic}
\end{algorithm}

\begin{table}[t]
\centering
\small
\setlength{\tabcolsep}{4pt}
\caption{\textbf{Constants.} They are the same for all suites.}
\label{tab:const}
\begin{tabular}{@{}>{\raggedright\arraybackslash}p{.40\linewidth}>{\raggedright\arraybackslash}p{.55\linewidth}@{}}
\toprule
Quantity & Value \\
\midrule
decision interval & 10 control steps at 20\,Hz \\
pictures & fixed and wrist camera, $128\times128$ \\
image encoder & DINOv2 ViT-S/14, frozen, two layers, pictures enlarged to $224\times224$ ($448\times448$ for the networks that find contacts) \\
reader, per camera & two $3\times3$ convolutions, 32 key points, linear $64\to64$ \\
hand state $p$ & 11 numbers (position, rotation, fingers) \\
instruction $\ell$ & 384 numbers, frozen encoder~\cite{cpack} \\
\midrule
imagined look & 3 hidden layers of 512, 5{,}000 steps \\
usual surprise & hidden width 128, 3{,}000 steps \\
weight of the prior $\rho$ & $\nu=2$ usual looks \\
\midrule
prior of a moved contact & $\omega=\frac12$, $A=0.5$\,m$^2$ \\
a look says nothing & $\kappa_0=0.1$ \\
error at the own hand & $s_h=6$\,mm if the camera is in place \\
price of a change of order & $\gamma=0.85$, $\delta_0=0.02$ \\
networks that find contacts & two U-Nets, \nEyesM\,M parameters each, shared by the suites; 16{,}000 steps, the second one 4{,}000 more with the novelty; batch 48 \\
\midrule
intuition memory & 5 networks, 3 hidden layers of 1{,}024 \\
training of the memory & 4{,}000 steps, batch 512, AdamW, $10^{-3}$, $\beta=0.5$~\cite{betanll} \\
input noise of the memory & 0.1 to 0.8 of the spread per input \\
\midrule
limits of $T$ & 0.9 and 0.1 \\
widening of $P$ at a pause & factor $16^{\,1-T_\text{pause}}$ \\
usual ways & covariance $+\,4$\,mm$^2$ \\
errors of the memory & 0.16, 0.105, 0.15 per command ($x,y,z$), correlated over 5.5 steps \\
\midrule
denoiser $f_\theta$ & transformer, 10 layers of width 384, 20.6\,M parameters, one for all tasks \\
unknown & 32 commands; pictures of both cameras after 4, 8, \dots, 32 commands, at test time after 4, 8, 16, and 32 ($8\times8$ places, 64 numbers each) \\
noise levels & $\ln s\sim\mathcal N(0,1.4^2)$; at test time \nLater{} steps from $s=8$ to $0.08$ \\
training of the denoiser & 12{,}000 and 14{,}000 steps, a cosine schedule for each part, weight of the pictures $\frac14$ and $\frac12$, batch 160, AdamW, $3\times10^{-4}$, dropout 0.1, weight decay 0.05, averaged weights (0.999) \\
\bottomrule
\end{tabular}
\end{table}

\para{Look.}
The two pictures pass through the frozen encoder, whose features ($16\times16$ places, 384 numbers from each of two layers) are read by one small trained network per camera.
A spatial softmax turns 32 feature maps into 32 key points, and a linear layer mixes the 64 coordinates.
The reader is trained together with a standard denoiser, a one-dimensional U-Net~\cite{diffusionpolicy} over 16 steps of commands and hand motion, by the noise-prediction loss, and is then kept fixed.
At test time, this U-Net is not used. It is the standard denoiser of \cref{fig:identity}a.
The training pictures are shifted by up to six pixels and receive standard color augmentation (brightness, contrast, saturation, hue, blur, and pixel noise).

\para{Imagined look.}
The imagined look is learned by regression from the hand state, the number of finished grasps (0, 1, or 2 and more), and the instruction.
On unseen demonstrations, the imagined looks explain \nAheadFlo\% to \nAheadFhi\% of the variance of what the fixed camera shows half a second later and \nAheadWlo\% to \nAheadWhi\% for the wrist camera, whereas the present look explains only \nStayFlo\% to \nStayFhi\% and \nStayWlo\% to \nStayWhi\%.
The usual surprise is learned from the squared errors that this network makes on demonstrations left out of its training (five folds).
At test time, the network is asked at the hand state that the model foresees for the end of the commands that it has just chosen. The place of the hand comes from the linear forward model, and its rotation and its fingers come from the small network that also serves the imagined pictures (see \emph{Denoiser}). At the next decision, the hand is measured, and the network is asked again at the measured state, because the hand may have been held back, for example by a drawer.
Surprises are measured in units of the usual spread of each number, and \cref{eq:noise} uses
\begin{equation}
\rho(R)=\nu\Big[\log(1+R)+\frac{1}{1+R}\Big],\qquad \nu=2,
\end{equation}
which is what two looks with exactly usual surprises would add.
$R$ is searched on a grid of zero and 61 logarithmically spaced values from 0.01 to 1{,}000.
The wrist camera moves with the frame $F$. Its imagined look is that of the hand pose in the current frame. The fixed camera does not move. Its surprise is therefore taken at the hand pose itself, and the weighed surprise is added to the look imagined for the pose in the frame, where the memory is asked.

\para{Contacts.}
The closings and openings of the fingers in the demonstrations give one ordered list of contacts per task.
Contacts without the fingers, such as a push, and the end of a motion are added where the hand comes to its lowest or farthest point.
The 40 tasks of LIBERO have 98 contacts: 45 grasps, 42 releases, five touches, and six ends. An end that lies within 4.5\,cm of the contact before it is treated as one with this contact, which leaves 96.
For each contact we store the mean place $\bar p_n$ of the hand and its variance $P_n$ over the demonstrations.

\para{Look of the fixed camera.}
A U-Net reads the picture of the fixed camera and the features of the frozen encoder. It is asked with the instruction of the task and the number of the contact and returns a probability map over the picture and a border of 32 pixels around it. A second U-Net of the same form also reads the novelty of every place, and the logarithms of the two maps are averaged.
The camera matrix of the standard scene turns a point of the map into a displacement $d$ at the usual height of the contact.
The \emph{novelty} of a place is one minus the largest cosine similarity between its feature and the features that the first pictures of the demonstrations of this task show at the same or at a neighboring place.
The second network reads it together with its median over the picture, so that it can tell a change at one place from a change of the whole picture.

The training pictures are recombined from the first pictures and from later moments of the demonstrations: the objects are cut out and put at other places, alone or together with their neighbors.
In this practice, a contact is at its usual place with probability of about $\frac12$ and anywhere on the table otherwise. Contacts at a piece of furniture are moved less often, but the same distribution is assumed for all.
The second network continues from the first one with pictures of a wider kind: in half of them, objects receive other colors or patterns or are replaced by another object at the same place, which does not count as a movement, and the pictures become darker, noisier, blurred, or hazy.
It therefore learns that an unusual appearance alone is no evidence for a movement.
The map is a posterior under the distribution $p_\mathrm{tr}$ of this practice, and division by $p_\mathrm{tr}(d)$ gives the likelihood ratio $L(d)$. For the usual place, the variance in \cref{eq:belief} is that of the practice, \ie the larger one of $P_n$ and $(1\,\mathrm{cm})^2$ plus $(1.5\,\mathrm{cm})^2$ for the error of the networks.
Identical objects are told apart by the smallest movement that explains the picture.

A look can also be misleading.
The factor in \cref{eq:belief} is therefore $(1-\kappa)\,L(d)+\kappa$, where $\kappa=1-(1-\kappa_0)(1-p_\mathrm{cam})$ is the probability that the look says nothing.
The probability $p_\mathrm{cam}$ that the camera itself has been moved follows from the error $e_h$ with which the networks find the robot's own hand,
\begin{equation}
p_\mathrm{cam}=\frac{1/A}{1/A+\mathcal N(e_h;0,s_h^2I)} .
\end{equation}
A contact is taken as moved to the peak $\hat d$ of the displaced part of the belief if this part holds more probability within 4\,cm of $\hat d$ than the usual place holds.

\para{Looks of the wrist camera.}
For every grasp of a task, the demonstrations give the usual appearance of the object in the wrist camera at each height of the hand.
During an approach, each look is compared with this appearance at possible displacements, and the evidence of all looks of the approach is added to the belief.
A place that is out of view counts neither for nor against.
If the fixed camera has found a moved contact, the belief of the wrist camera starts from what the fixed camera has left.
Otherwise, it starts from the usual spread of the contact, mixed with 10\% of a uniform distribution over 24\,cm.
The mean of the belief is multiplied by the probability that the hand is on its direct way to this grasp, which a small network computes from the state of the hand.
When the frame changes by more than 3\,cm, the hand first moves with it.

For a release, the place that receives the held object is found in the same way, unless the search gave false alarms on the demonstrations. This leaves 30 of the 45 grasped objects, and the others are released without this search.
Its height is the height of the plane on which the views of different demonstrations agree best.
Its appearance is stored at $3\times3$, $5\times5$, or $7\times7$ points with a spacing of 24\,mm, whichever smallest size finds the place on demonstrations that were left out.
In a scene that the fixed camera has found unchanged, the frame moves only if one place holds at least 90\% of the posterior and lies farther from the usual position than the demonstrations do. This distance is measured on left-out demonstrations, of which at most 2\% exceed it, and is 3.5\,cm on Spatial and 4.5\,cm on the other suites.

\para{Finished contacts.}
One object has one displacement.
After a release or a touch, the frame of this moment enters the belief of every later contact at the same object as one more look, with the variance $P_n$ of the contact.

\para{Frame of the memory.}
Between contact $n$ and contact $n+1$, the frame is
\begin{equation}
F=\hat d_n+\xi\,(\hat d_{n+1}-\hat d_n),\qquad \xi\in[0,1],
\label{eq:frame}
\end{equation}
where $\xi$ is the finished share of the free part of the way.
The free part begins when the hand has covered half of its way up from the last contact and ends when it begins to come down to the next one, as measured in the demonstrations.
A way without a top, such as a push, is free from end to end.
The frame can only change together with the hand.
If the hand is not fast enough for the recalled motion and the change of the frame, the recalled motion waits until the frame has arrived.
If a contact has been moved, the place of the next release is foreseen as well. At every decision before the release, \cref{eq:one} combines the usual with the foreseen place, and the frame moves by the correction, whatever $T$ is. The error of this foresight, measured on left-out demonstrations for each number of steps ahead, is added to the variance of the usual place.

\para{New orders.}
New orders are formed from the tasks of Goal and LIBERO-10. All tasks of Spatial and Object have the same order, one grasp and one release, and an unknown instruction is matched there with a known one.
Every known instruction is divided into one piece per contact, which consists of the words that lead to an object and the name of the object.
A string $\pi$ of known contacts is expressed by joining such pieces or by putting other names into a known instruction with the same kinds of contacts.
With these words $\ell_\pi$, the model reads
\begin{equation}
    \hat\pi=\arg\min_\pi\;\big(\delta(\ell,\ell_\pi)+\delta_0\big)\,/\,\gamma^{\,n(\pi)},
    \label{eq:order}
\end{equation}
where $\delta$ is the distance in the space of the sentence encoder~\cite{cpack}. Each change costs a factor $\gamma<1$, the prior of \cref{eq:least}, and a known instruction needs no change.
The number $n(\pi)$ of changes counts the jumps from one demonstration to another, a start in the middle of a demonstration, an end before its end, and the contacts from a scene that does not look like the present one.
Two changes of coordinates connect the memories of different demonstrations.
First, the memory of the next contact believes that the hand comes from the last contact of \emph{its} demonstration, and the frame starts with the difference between this place and the place of the hand.
Second, if the hand holds another object than in the recalled demonstration, the pose $H$ of the hand is read as $H\,Q^{-1}Q'$, where $Q$ and $Q'$ are the poses of the hand relative to the held and to the demonstrated object at the grasp.
Both changes are exact, and nothing is learned for them.

\para{Forward model and usual ways.}
The next displacement of the hand is a linear function of the last two displacements, of the last command, and of the present command, fitted to the demonstrations by least squares.
The usual ways are the paths of the hand before and after each grasp of each task, aligned at the closing of the fingers and described by a mean and a covariance for each step.
The foreseen place is evaluated five steps after the recalled closing command.
If no closing is recalled and the hand is on a usual way ($\chi^2_3$, 99.7\%), the place at the end of the decision is used.

\para{Fusion.}
A standstill is measured in the frame of the memory, so that a hand that only moves with the frame counts as pausing.
In the implementation, the cost of the way in \cref{eq:fuse} is summed over all steps near the grasp with weight 4 while the fingers close, the closing step $j$ may move from its recalled value $j_m$ at the cost of $((j-j_m)/3)^2$, and the commands are limited to their valid range.
On the changed tasks, $T_\text{place}$ exceeds 0.9 after \nFuseMin\% to \nFuseMax\% of the fusions, depending on the suite.

\para{Denoiser.}
A future picture is described by the features of the frozen encoder at $8\times8$ places, reduced to 64 numbers each by their principal components over the demonstrations.
For the commands, $\mu$ is the recalled mean, $\Sigma$ follows from the variance that the memory predicts and from the disagreement of its five networks, scaled on unseen demonstrations, and $U\Lambda U^\top$ is the correlation of the errors of the memory there, shrunk by 10\% toward the identity.
For a picture $\tau$ steps ahead, a small network fitted to the demonstrations gives the hand $\hat p_{t+\tau}$ that the commands lead to.
The mean is $\bar v(\hat p_{t+\tau})+\eta_\tau\,(v_t-\bar v(p_t))$, where $\bar v$ is the picture that the demonstrations show at a pose of the hand, $v_t$ is the present picture, and $\eta_\tau$ is the share of the present surprise that lasts for $\tau$ steps, learned by regression. The variance is that of the errors of this mean, and one call of $f_\theta$ at the highest noise completes it to the first step of the pictures.
The tokens of $f_\theta$ are the context (both pictures, the look, the hand, the instruction, and the number of finished grasps), the commands (two steps per token), and the picture of one future moment at a time. The context attends to itself, the commands also to the context, and the pictures to both.
In training, the covariance of the commands is widened by a random factor between 1 and 16 in 60\% of the samples, and $f_\theta$ is told this factor.
At test time, the later steps run through the levels $s_1=8>\dots>s_{\nLater}=0.08$, which are evenly spaced in $\arctan s$, with the usual deterministic update~\cite{ddim},
\begin{equation}
m_{s_1}\sim\mathcal N\big(\hat a,\,P+s_1^2\Sigma^2\big),\quad m_{s_{j+1}}=\hat x_j+\frac{s_{j+1}}{s_j}\,(m_{s_j}-\hat x_j),
\label{eq:sampler}
\end{equation}
where $\hat x_j=D_{s_j}(m_{s_j},c)$, and $P$ and $\Sigma^2$ are widened by the factor $16^{\,1-T_\text{pause}}$. The last $\hat x_j$ is the answer.
At a standstill, the present picture enters with the trust $g^k$ of its camera.
During the training of $f_\theta$, the recalled commands come from memories that have not seen the same demonstration, so that it learns to correct the errors that a recall makes in a new situation.

\para{Special situations.}
After an empty grasp (the fingers close to less than 3\,mm), the hand rises, looks again, and repeats the approach.
If the hand fails to follow two fused motions toward a grasp in a row, it also rises and looks again. No new attempt begins within the last 60 control steps.
If an episode starts from an unfamiliar pose, the hand first moves on a straight line to the nearest start of the demonstrations, for at most twelve decisions, with commands that are proportional to the steps of this line.
An instruction with an unknown wording is matched to the nearest known instruction in the space of the sentence encoder, among those whose usual first look agrees with the present one.
The model knows the pose of the fixed camera in the standard scene. It is not told when a camera has been moved.

\para{Memory alone and standard denoiser alone.}
The memory alone executes its recalled commands at every decision.
The \emph{standard denoiser alone} is the U-Net of \cref{fig:identity}a, which runs all 16 steps at every decision; because it predicts the noise and cannot give the first answer (\cref{app:proofs}), this answer is set to the center of the normalized commands.
Both read the look as seen and use no other part of \method{}. On the changed scenes of \cref{tab:ablation}, the memory alone solves \nToM\% and the standard denoiser alone \nToD\%, against \nToP\% behind the front end of \method{}. In the standard scenes, the memory alone solves \nStdMemAlone\% of the 2{,}000 episodes and the standard denoiser behind the front end \nStdSameFront\%, against \nHomeOurs\% for the complete model.

\para{Training data.}
The reader and the standard denoiser are trained on all 50 demonstrations per task.
The memory, the imagined look, and $f_\theta$ are trained on 45, and the other five serve to measure their errors, which are the covariances $P$ and $R_a$ and the statistics of \cref{app:results}. The loss on two of these five sets the length of the training of $f_\theta$, and its imaginations are measured on the other three.
\nSeedApp{}

\para{Two arms.}
On RoboTwin~2.0, one model controls all 50 tasks.
Its intuition memory is again an ensemble of five multilayer perceptrons that is trained by regression.
It reads the joints of both arms, the instruction, the number of past contacts, and for each hand the place and the direction of its next contact, seen from the hand, and it returns the next 32 joint targets with their variance.
The objects stand at new places in every episode of this benchmark, also in the demonstrations, so that the memory is always asked relative to a contact that the eyes have found.
One network marks the contacts in the picture of the head camera, a second one looks at the marked place again from near and finds the direction of the grasp, and a third one corrects the place with the wrist camera of the hand.
The known calibration of the cameras turns a point in the picture into a point in space, and the far edge of the table gives the height of the table, which changes in the randomized scenes.
If a stage of the task takes much longer than in the demonstrations, the arms return to the start pose and the task begins again.
The model imagines no look and runs no later step of the imagination. All networks learn from the 2{,}500 clean demonstrations.

\para{One model for all tasks.}
The row \emph{one model} of \cref{tab:main} is a single model for the 40 tasks. It is significantly more successful than each public WAM: against \nBestName, it wins \nOneW{} tasks and loses \nOneL{} ($p=\nOneP$, and $p=\nOneClusP$ when all changed versions of a task are counted as one case). It has the same architecture and the same constants, and its reader and its memory learn from the 2{,}000 demonstrations of the four suites. The denoiser and the networks that find the contacts are shared by all tasks in both cases. In both cases, an instruction is matched with the ten tasks of its suite.

\section{Evaluation Protocol}
\label{app:protocol}

\para{Sample of changed tasks.}
The 10{,}030 tasks of LIBERO-Plus form 28 groups (four suites and seven kinds of change).
We put the tasks of each group into one random order with a fixed seed and take the first 15\%, which gives \nTasks{} tasks.
The sample was fixed before any row of \cref{tab:main} was run, and it is the same for all methods.

\para{Development.}
The design and the constants of \method{} were chosen on 2{,}997 other tasks of LIBERO-Plus, none of which belongs to the sample, on scenes of our own with displaced objects, which differ from those of \cref{fig:results}b, and on scenes of RoboTwin~2.0 with other random seeds than the official test.
Earlier versions of \method{} were also run on the test tasks of the benchmarks, and the kinds of their failures were known, but the final design and its constants were chosen on the development tasks and scenes.

\para{Runs.}
All results of \method{} and of its variants belong to one final model with fixed networks and constants. The network of its later steps was trained last and accepted on unseen demonstrations and on development scenes.
With this model, we ran the sample of LIBERO-Plus and the displaced scenes completely for each of the three seeds, and the standard scenes, LIBERO-PRO, and the 8{,}512 tasks of LIBERO-Plus outside the sample completely for seed 0.
For the single model and for the variants that call the later steps in some episodes only, the episodes in which the later steps had been called with an earlier version of their network were run again; in all other episodes, no decision depends on it. Such a repetition counts only if it calls the later steps too, because a second attempt would not be a fair test.

\para{Public WAMs.}
\Cref{tab:base} lists the released checkpoints and settings.
Each model runs with its own code for preprocessing, normalization, and sampling.
On LIBERO-Plus, every method receives the instruction of the original task, and the changed instruction in the tasks whose wording is changed.
This choice and the longer step limits below favor all methods alike. Faster-WAM, Cosmos Policy, and UNITAS succeed more often in our runs than in the papers (\cref{tab:reported}).
Eight of the nine public WAMs use one checkpoint for all suites. \method{} has one reader and one memory per suite, and the row \emph{one model} of \cref{tab:main} shows one of each for all of them. In both cases, an instruction is matched with the ten tasks of its suite (\cref{app:details}).
UNITAS additionally receives the depth images of both cameras. \method{} knows the pose of the fixed camera in the standard scene and the contacts of the demonstrations, but it receives neither depth images nor the pose of a camera that has been moved.
The success rates in the standard scenes confirm that every model runs as intended.
\begin{table}[t]
\centering
\scriptsize
\setlength{\tabcolsep}{2.8pt}
\caption{\textbf{Public WAMs}, with released LIBERO checkpoints and settings. Light-WAM has one checkpoint per suite, and every other checkpoint covers all four suites. E2EWAM and Cosmos Policy execute 16 commands before the next decision, the others ten. \emph{Steps}: denoising steps. \emph{Std.}: our run on the 2{,}000 standard episodes of LIBERO (\%). LoopedWAM~\cite{loopedwam} is not the Looped-WAM of~\cite{loopedwamb}.}
\label{tab:base}
\begin{tabular}{@{}llcc@{}}
\toprule
Method & Checkpoint & Steps & Std. \\
\midrule
Fast-WAM~\cite{fastwam} & \texttt{libero\_optional\_idm\_2cam224} & 10 & 97.2 \\
RealtimeWAM~\cite{realtimewam} & \texttt{realtimewam\_libero\_fast} & 1 & 97.2 \\
LoopedWAM~\cite{loopedwam} & \texttt{LoopedWAM/policy} & 10 & 96.0 \\
Faster-WAM~\cite{fasterwam} & \texttt{faster\_wam\_libero} & 10 & 98.5 \\
Light-WAM~\cite{lightwam} & \texttt{lightwam\_libero} & 1 & 94.7 \\
GoWAM~\cite{gowam} & \texttt{gowam\_libero} & 10 & 97.5 \\
E2EWAM~\cite{e2ewam} & \texttt{E2EWAM-FT-LIBERO} & 20 & 98.6 \\
Cosmos Policy~\cite{cosmospolicy} & \texttt{Cosmos-Policy-LIBERO-Predict2-2B} & 5 & 98.1 \\
UNITAS~\cite{unitas} & \texttt{unitas\_libero\_finetuned} & 10 & 99.7 \\
\bottomrule
\end{tabular}
\end{table}

\para{Step limits.}
On LIBERO and LIBERO-Plus, all methods may take 400 control steps, and 700 on LIBERO-10.
Common evaluation code uses 220, 280, 300, and 520 steps for the four suites.
With these limits, \method{} succeeds on \nStrictAll\% of the \nTasks{} changed tasks and the public WAMs on \nStrictLo\% to \nStrictHi\%.

\para{LIBERO-PRO.}
We report the two changes that ask for another motion, each with the 40 tasks of LIBERO and 50 episodes per task.
We use the released scenes and start states and the common limits of 220, 280, 300, and 520 steps, and we run every episode once.
The other results of \cref{fig:results}a are reported in the papers of PrismWAM~\cite{prismwam}, Phoenix~\cite{phoenixwam}, and SANA-Robot~\cite{sanarobot}, which also reports GAM~\cite{gam}, and in~\cite{cdsgrad} (Cosmos Policy). Continuous Reasoning~\cite{contreason} and GAM are the strongest policies without a prediction of the future that we found for this training data.
Beyond WAMs, RageVLA, which is trained on 132{,}610 further demonstrations from the simulator, reports up to 59.8\% for Position and 52.3\% for Task~\cite{ragevla}, and systems that plan with a language model and depth images report higher values~\cite{onelook,eva}.
To measure the effect of the moved memory, we run every tenth of these episodes, \ie \nProFixN{} for each of the two changes, with a memory that stays fixed (as in \cref{tab:ablation}).
For Position, \nProPosWon{} of them are solved only by the complete model and \nProPosLost{} only by the fixed memory; for Task, these numbers are \nProTaskWon{} and \nProTaskLost{}.

\para{Scenes with displaced objects.}
The \nFarN{} scenes of \cref{fig:results}b are drawn at random for the 40 tasks of LIBERO, up to ten per task.
One or two objects of the task are put 12 to 40\,cm away from their usual places.
A scene is kept if every moved object stands upright where it was put, touches nothing else, shows at least 30\% of the pixels that it usually shows to the fixed camera, and lies between 0.35 and 0.78\,m from the base of the arm.
Most of the scenes that fail these conditions fail because no free place is left on the table, so that some tasks have fewer than ten scenes: there are \nFarSuites.
The scenes were drawn once. Earlier versions were also run on them, but the final design and its constants were chosen on other scenes.
At the first look, \method{} places \nLocFive\% of the \nLocN{} displaced contacts within 5\,cm of the true place, with a median error of \nLocMed\,cm. In four quarters of their distance, the median error is \nLocQA, \nLocQB, \nLocQC, and \nLocQD\,cm. Of the \nLocHome{} contacts that stay, it takes \nLocFalse{} for displaced.
The instruction is not changed, although a moved bowl of Spatial may no longer stand where the instruction describes it.
\Cref{tab:farsuite} gives the success rate of every suite. The public WAMs run on these scenes with the settings of \cref{tab:base} and the same step limits as \method{}. \begin{table}[t]
\centering
\scriptsize
\setlength{\tabcolsep}{1.4pt}
\caption{\textbf{Scenes with displaced objects, suite by suite.} Success rate (\%) in the 281 scenes; $p$: exact paired test against \method{}. The last three rows are controls (\cref{tab:ablation,app:details}).}
\label{tab:farsuite}
\begin{tabular}{@{}lcccccc@{}}
\toprule
 & Spatial & Object & Goal & LIBERO-10 & All & \\
Method & (40) & (100) & (72) & (69) & (281) & $p$ \\
\midrule
UNITAS & 20.0 & 25.0 & 26.4 & 24.6 & 24.6 & $3\!\times\!10^{-37}$ \\
E2EWAM & 32.5 & 30.0 & 29.2 & 23.2 & 28.5 & $1.9\!\times\!10^{-30}$ \\
Cosmos Policy & 2.5 & 10.0 & 5.6 & 4.3 & 6.4 & $6\!\times\!10^{-57}$ \\
Faster-WAM & 5.0 & 13.0 & 15.3 & 4.3 & 10.3 & $1.9\!\times\!10^{-52}$ \\
\midrule
\rowcolor{rowours} \method{} & 67.5 & 79.0 & 77.8 & 78.3 & 76.9 & -- \\
\quad memory fixed & 0.0 & 9.0 & 12.5 & 17.4 & 10.7 & $2\!\times\!10^{-53}$ \\
\quad memory alone & 12.5 & 6.0 & 5.6 & 0.0 & 5.3 & $1.4\!\times\!10^{-56}$ \\
\quad standard denoiser alone & 15.0 & 4.0 & 1.4 & 0.0 & 3.9 & $2\!\times\!10^{-60}$ \\
\bottomrule
\end{tabular}
\end{table}
{}
\Cref{fig:strips} shows one of these scenes.

\begin{figure*}[t]
\centering
\input{fig/strips}
\caption{\nStripCaption}
\label{fig:strips}
\end{figure*}

\para{Scenes with turned objects.}
The scenes above keep the orientation of every object.
We drew \nTurnN{} further scenes in the same way after the design was fixed, in which the objects of interest are turned by 30$^\circ$ to 180$^\circ$ to either side about the vertical axis: in \nTurnHomeN{} scenes at their usual places and in \nTurnFarN{} scenes also 12 to 40\,cm away.
\Cref{tab:turned} compares \method{} with the three public WAMs that are strongest in the displaced scenes (\cref{fig:results}b), which run as there; each model ran once.
With turned objects at their usual places, \method{} solves \nTurnHomeOurs\% of the scenes and the public WAMs \nTurnHomePubLo\% to \nTurnHomePubHi\%; none of them differs significantly from \method{} (exact sign test, $p\ge\nTurnHomePubMinP$).
If the turned objects are also displaced, \method{} solves \nTurnFarOurs\% and the public WAMs \nTurnFarPubLo\% to \nTurnFarPubHi\% (\cref{fig:results}c).
In \nTurnRoundN{} scenes, all turned objects are round (bowls, plates, cans, and the wine bottle), so that a turn changes their texture but not their shape; the last two lines of the table separate these scenes from those with other turned objects.

\begin{table}[t]
\centering
\caption{\textbf{Turned objects.} Success rate (\%) in \nTurnN{} scenes in which the objects of interest are turned by 30$^\circ$ to 180$^\circ$ about the vertical axis; each model ran once. Also displaced: 12 to 40\,cm away. Round: bowls, plates, cans, and the wine bottle. Bold: significantly more successful than each other model of the table (exact sign test, $p<0.05$).}
\label{tab:turned}
\footnotesize
\setlength{\tabcolsep}{3.2pt}
\begin{tabular}{@{}lrcccc@{}}
\toprule
Scenes & $n$ & \method{} & E2EWAM & UNITAS & Faster-WAM \\
\midrule
all & 201 & \textbf{76.6} & 61.2 & 58.7 & 51.2 \\
\midrule
usual places & 108 & 88.0 & 88.9 & 91.7 & 91.7 \\
also displaced & 93 & \textbf{63.4} & 29.0 & 20.4 & 4.3 \\
\midrule
round objects & 98 & \textbf{91.8} & 69.4 & 65.3 & 59.2 \\
other objects & 103 & 62.1 & 53.4 & 52.4 & 43.7 \\
\bottomrule
\end{tabular}
\end{table}

\para{RoboTwin~2.0.}
We follow the official test: 50 tasks, the settings \texttt{demo\_clean} and \texttt{demo\_randomized}, and for each of them the first 100 scenes, starting with seed 100{,}000, that the scripted expert of the benchmark can solve.
The step limits, the success checks, and the wordings are those of the benchmark.
The networks are trained only on the 50 clean demonstrations that the benchmark publishes for each task.
\method{} succeeds on \nRtClean\% of the clean and on \nRtRandom\% of the randomized scenes.
Published WAMs that follow the same rule report 57.4\% to 95.3\% in the clean and 1.9\% to 86.5\% in the randomized scenes; the tables of~\cite{kairos32,awomo,ezerofive} collect these results, and further ones are reported in~\cite{prismwam,cogact2,sanarobot,phoenixwam,internw0,uniwam}.

\para{Tests.}
Two methods are compared on the same tasks by the exact two-sided sign test on the tasks that only one of them solves.
The changed versions of one task may succeed or fail together. We therefore also count, for each of the 40 tasks of LIBERO, how many more of its changed versions one method solves than the other, and test the sum of these 40 differences by flipping their signs at random ($10^6$ draws). \method{} remains significantly more successful than each public WAM (largest $p=\nClusP$); against \nBestName, the difference is \nClusUn{} points (95\% interval \nClusLo{} to \nClusHi).

\para{Time.}
All times are measured on an NVIDIA RTX~4090 on which no other program computes, with eight CPU threads, from the raw observation in main memory to the commands, with the GPU synchronized and without compilation.
GoWAM, E2EWAM, Cosmos Policy, and UNITAS are measured on a second machine with the same type of GPU, where Light-WAM needs 111\,ms instead of 99\,ms.
The public WAMs run with their released inference code and settings, and we report the median of 100 decisions after ten decisions to warm up.
For \method{}, we report the median of all \nMsDecN{} decisions in two runs of ten episodes of LIBERO-10. Their mean is \nMsMean\,ms and their 95th percentile \nMsTail\,ms. The row \emph{one model} is measured in the same way.
\Cref{tab:parts} lists the parts. The time of all later steps includes the pictures of both cameras at four future moments. The look for the next decision is imagined after the commands have been sent, while the robot moves, and takes \nMsAhead\,ms more.
The times depend on the implementation and the GPU: with optimized GPU code, the authors of RealtimeWAM report 27.2\,ms on an RTX~4090~D~\cite{realtimewam}, and those of UNITAS report 55.8\,ms on an RTX~5090~D~\cite{unitas}. \method{} runs in plain PyTorch without such optimization.
\begin{table}[t]
\centering
\small
\setlength{\tabcolsep}{5pt}
\caption{\textbf{Time of each part} of \method{} in ms (median, RTX~4090, plain PyTorch).}
\label{tab:parts}
\begin{tabular}{@{}lr@{}}
\toprule
Part & ms \\
\midrule
Look: image encoder and reader & 16.5 \\
Contacts: maps of the fixed camera, frame $F$ & 4.9 \\
Expectation and first fusion & 4.4 \\
Memory: first step of imagination & 3.1 \\
\midrule
Whole decision, median & 29.7 \\
\quad first step only & 28.3 \\
\quad with foreseen outcome and fusion & 45.3 \\
\quad with all later steps & 105.3 \\
Look for the next decision (after the commands) & 3.0 \\
Memory alone & 23.2 \\
Standard denoiser alone, all 16 steps & 186.0 \\
\bottomrule
\end{tabular}
\end{table}

\section{Further Results}
\label{app:results}

\para{Changed scenes.}
\Cref{fig:changes} shows one task under the five kinds of change of LIBERO-Plus that alter the scene or the view.
\input{fig/changes}

\para{All 10{,}030 changed tasks.}
\Cref{tab:full} gives the success rates of \method{} on the complete benchmark.
\method{} solves \nFullN{} of the 10{,}030 tasks (\nFull\%), and \nFullStrict\% with the shorter step limits.
\nFullNewText{}
\begin{table}[t]
\centering
\footnotesize
\setlength{\tabcolsep}{8pt}
\caption{\textbf{\method{} on all 10{,}030 tasks of LIBERO-Plus}, suite by suite.}
\label{tab:full}
\begin{tabular}{@{}lccc@{}}
\toprule
Suite & Tasks & Solved & Success (\%) \\
\midrule
Spatial & 2{,}402 & 2{,}369 & 98.6 \\
Object & 2{,}518 & 2{,}447 & 97.2 \\
Goal & 2{,}591 & 2{,}462 & 95.0 \\
LIBERO-10 & 2{,}519 & 2{,}497 & 99.1 \\
\midrule
\rowcolor{rowours} All & 10{,}030 & 9{,}775 & \textbf{97.5} \\
\bottomrule
\end{tabular}
\end{table}

\para{Results reported by others.}
\Cref{tab:reported} lists totals on LIBERO-Plus from other papers.
The protocols may differ, for example in the step limits.
\begin{table}[t]
\centering
\footnotesize
\setlength{\tabcolsep}{6pt}
\caption{\textbf{Results reported on LIBERO-Plus.} \emph{Reported}: total success rate (\%) as given in the papers (Cosmos Policy: as given in~\cite{phoenixwam}; Flex-$\pi$: with instructions cleaned by its authors; Looped-WAM: with adaptive depth). \emph{Our run}: released checkpoint on our sample of 1{,}518 changed tasks. For \method{}: all 10{,}030 tasks and the same sample. $^\dagger$Trained with the training set of LIBERO-Plus; mean over the seven kinds of change (\method{}: \nFullKindMean\% by this mean). Bottom: a language model steers the policy during the episode ($^\ddagger$99.4 when the tasks are attempted repeatedly; $^\S$on 120 tasks).}
\label{tab:reported}
\begin{tabular}{@{}lcc@{}}
\toprule
Method & Reported & Our run \\
\midrule
Looped-WAM~\cite{loopedwamb} & 71.5 & -- \\
ST-WAM~\cite{stwam} & 72.8 & -- \\
EdgeWAM~\cite{edgewam} & 73.6 & -- \\
Faster-WAM~\cite{fasterwam} & 73.6 & 83.4 \\
PAD-WAM~\cite{padwam} & 73.7 & -- \\
VLA-JEPA~\cite{vlajepa} & 78.1 & -- \\
GoWAM~\cite{gowam} & 78.7 & 78.4 \\
PrismWAM~\cite{prismwam} & 79.4 & -- \\
RoT-WAM~\cite{rotwam} & 80.7 & -- \\
Cosmos Policy~\cite{cosmospolicy} & 82.2 & 86.4 \\
World Pilot~\cite{worldpilot} & 84.7 & -- \\
NowWAM~\cite{nowwam} & 87.7 & -- \\
$\Delta$WAM~\cite{deltawam} & 87.8 & -- \\
Flex-$\pi$~\cite{flexpi} & 88.6 & -- \\
E0.5~\cite{ezerofive} & 88.8 & -- \\
UNITAS~\cite{unitas} & 89.1 & 94.8 \\
OA-WAM~\cite{oawam} & 90.5 & -- \\
UniWAM~\cite{uniwam} & 92.6 & -- \\
InternW0-$\Delta$~\cite{internw0} & 92.8 & -- \\
Kairos3.2~\cite{kairos32} & 92.9 & -- \\
SANA-Robot~\cite{sanarobot} & 94.0 & -- \\
CogACT2~\cite{cogact2} & 94.6 & -- \\
Phoenix~\cite{phoenixwam} & 94.8 & -- \\
Awomo-0.5I$^\dagger$~\cite{awomo} & 95.9 & -- \\
\midrule
\rowcolor{rowours} \method{} & \nFull & \nOurs \\
\midrule
RV-ICL$^\S$~\cite{rvicl} & 95.8 & -- \\
Kairos3.2 with an agent~\cite{kairos32} & 96.5 & -- \\
InteractVLA$^\ddagger$~\cite{interactvla} & 98.3 & -- \\
\bottomrule
\end{tabular}
\end{table}

\para{From the brain to the model.}
\Cref{tab:brain} lists the three features of the brain, the designs that carry them over, and the tests of each design.
The correspondence concerns the computation: no part is meant as a model of a brain area.

\begin{table}[t]
\centering
\scriptsize
\setlength{\tabcolsep}{2.6pt}
\caption{\textbf{From the brain to the model.} \emph{Lost\,/\,gained}: scenes of \cref{tab:ablation}.}
\label{tab:brain}
\begin{tabular}{@{}>{\raggedright\arraybackslash}p{.27\linewidth}>{\raggedright\arraybackslash}p{.31\linewidth}>{\raggedright\arraybackslash}p{.37\linewidth}@{}}
\toprule
Feature of the brain & Design & Tests \\
\midrule
\emph{Habit.} A practiced movement is recalled~\cite{logan1988,yin2006}, and motor memories are linked to contacts~\cite{mcgarity2020}. & \emph{Intuition memory}: the first denoising step, learned by regression and asked relative to the contacts (\cref{sec:memory}). & A memory that does not move loses \nToRLost{} scenes and gains \nToRWon{}; with it, the success rate hardly depends on the distance of the object (\cref{fig:results}b). \\
\addlinespace[2pt]
\emph{Weighing.} Expectation and senses are combined by their reliability~\cite{koerding2004,ernst2002}, and the cause of a mismatch is inferred~\cite{koerding2007,heald2021}. & \emph{Surprise attribution}: imagined against seen look, trust $g^k$, and the smallest change of the memory that explains the evidence (\cref{sec:expect}). & Pictures always trusted: \nToELost{} lost, \nToEWon{} gained; never trusted: \nToZLost{} and \nToZWon{}. The trust falls with the blur of a picture (\cref{fig:human}a). \\
\addlinespace[2pt]
\emph{Planning.} People plan to a limited depth~\cite{keramati2016}, and animals pause and simulate at a decision point~\cite{redish2016,johnson2007}. & \emph{Imagination on demand}: the confidence $T$ selects one step, one fusion, or the later steps (\cref{sec:depth}). & No foresight: \nToFLost{} lost, \nToFWon{} gained; all steps always: \nToALost{} and \nToAWon{}. The depth grows when objects are displaced (\cref{fig:human}b). \\
\bottomrule
\end{tabular}
\end{table}

\para{Trust and blur.}
The kind \emph{sensor noise} of LIBERO-Plus contains five disturbances (motion blur, Gaussian blur, zoom blur, fog, and glass blur), each in ten degrees, which the benchmark applies to the picture of the fixed camera only.
\Cref{fig:human}a pools the \nTrN{} tasks of this kind.
The rank correlation between the degree and the trust in the fixed camera is \nTrMotion{} for motion blur, \nTrGaussian{} for Gaussian blur, \nTrFog{} for fog, \nTrZoom{} for zoom blur, and \nTrGlass{} for glass blur.
In the \nTrNoneN{} tasks of the benchmark with a changed wording, whose pictures are not disturbed, the median trust in the fixed camera is \nTrNone.

\para{Depth of the decisions.}
\Cref{fig:human}b counts all decisions on the standard scenes, the sample of LIBERO-Plus (\emph{changed}), and the displaced scenes.
In the \emph{other} decisions (\nDpStdO\%, \nDpChO\%, and \nDpFarO\%), the hand only moves with the frame (\cref{eq:frame}) or follows one of the two routines. \Cref{fig:mech}b gives these shares for every kind of change.

\para{Variants of \cref{tab:ablation}.}
All variants use the networks and the constants of the final model, and the upper rows change one part of it.
\emph{Always trusted} hands the look as seen to the memory ($g^k=1$).
\emph{Never trusted} sets $g^k=0$ for both cameras. The memory reads only the imagined look, and the pictures serve only to find the contacts.
\emph{Does not move} keeps every contact at its usual place and in a known order, so that the search of the fixed camera, touch, and the foresight of a release have nothing to move. The wrist camera may still correct a grasp or a release by the displacement that it sees.
\emph{No foresight, no fusion} executes the recalled commands without asking where they lead.
\emph{Without the two routines} makes no new attempt after an empty grasp and does not move to a familiar pose first.
\emph{All steps always} keeps the imagined look and the moved memory but completes the imagination at every decision.
\nStdFrontText{}
\emph{Memory alone} executes the recalled commands at every decision, reads the look as seen, and uses no other part of \method{}.
The variant \emph{without the two routines} differs from the complete model only in the episodes in which a routine acts; only these are run again.

\para{The two thresholds.}
The depth of the imagination depends on two thresholds of the confidence: the robot acts on the recalled commands if $T>0.9$, and it starts the later steps when $T_\text{pause}<0.1$ and ends them when $T_\text{pause}>0.9$ (\cref{sec:depth}).
\Cref{tab:thresh} changes one threshold at a time, the value 0.9 in both of its uses, and repeats the displaced scenes and one third of the sample of LIBERO-Plus.
The success rates stay within \nThFarLo\% to \nThFarHi\% and \nThPlusLo\% to \nThPlusHi\%, and no variant differs significantly from the complete model.
Three runs of a suite in which the simulator stopped were repeated completely.
\begin{table}[t]
\centering
\caption{\textbf{The two thresholds of the confidence.} Success rate (\%) on the \nFarN{} displaced scenes and on one third of the sample of LIBERO-Plus (507 tasks) when one threshold is changed. \emph{Lost\,/\,gained}: solved only by the complete model\,/\,the variant. No difference is significant (exact sign test, $p\geq\nThMinP$).}
\label{tab:thresh}
\footnotesize
\setlength{\tabcolsep}{3.2pt}
\begin{tabular}{@{}llcccc@{}}
\toprule
\multicolumn{2}{@{}l}{Threshold} & \multicolumn{2}{c}{Displaced} & \multicolumn{2}{c}{LIBERO-Plus} \\
\cmidrule(lr){3-4}\cmidrule(l){5-6}
intuition & later steps & success & lost\,/\,gained & success & lost\,/\,gained \\
\midrule
\rowcolor{rowours} $T>0.9$ & $T_\text{pause}<0.1$ & 76.9 & & 97.4 & \\
$T>0.8$ & $T_\text{pause}<0.1$ & 75.1 & 8\,/\,3 & 97.8 & 0\,/\,2 \\
$T>0.95$ & $T_\text{pause}<0.1$ & 75.4 & 8\,/\,4 & 97.8 & 1\,/\,3 \\
$T>0.9$ & $T_\text{pause}<0.2$ & 76.9 & 6\,/\,6 & 98.0 & 0\,/\,3 \\
$T>0.9$ & $T_\text{pause}<0.05$ & 75.4 & 7\,/\,3 & 97.8 & 1\,/\,3 \\
\bottomrule
\end{tabular}
\end{table}

\nLimitsBlock{}

\para{Measurements of \cref{fig:identity}.}
Panel (a) shows the standard denoiser of \cref{app:details}, one U-Net per suite.
We record what \method{} gives to its denoiser at 493 looks of its own closed-loop runs in 32 changed tasks of LIBERO-Plus, eight per suite, which do not belong to the sample of \cref{sec:setup}.
For every look, eight imaginations start from different noise.
The directions are the 24 principal directions of the finished imaginations around their mean for the same look.
$P_u$ is the variance of the finished imaginations along direction $u$, averaged over the looks, and the gain of a step is the slope of its answer on its draft between the imaginations of the same look.
This gives $24\times15$ gains per suite, and none of the four suites has an $R^2$ below 0.997.
The spread $P_u$ is that of the network's own imaginations, so that the measurement asks whether its steps fit together as the formula says. A second measurement does not use them: if the variance of the unseen demonstrations takes the place of $P_u$, with noise of 24 levels added to all 34{,}029 states, the gains follow the formula with $R^2=\nLawDemoR$ and are smaller by \nLawDemoDev{} in the median.
Summed over all steps, the formula alone explains 72\% to 81\% of the variance of the answers without any fitted number. The rest is the non-linear part, which picks one of several ways to act.

\begin{figure*}[t]
\centering
\input{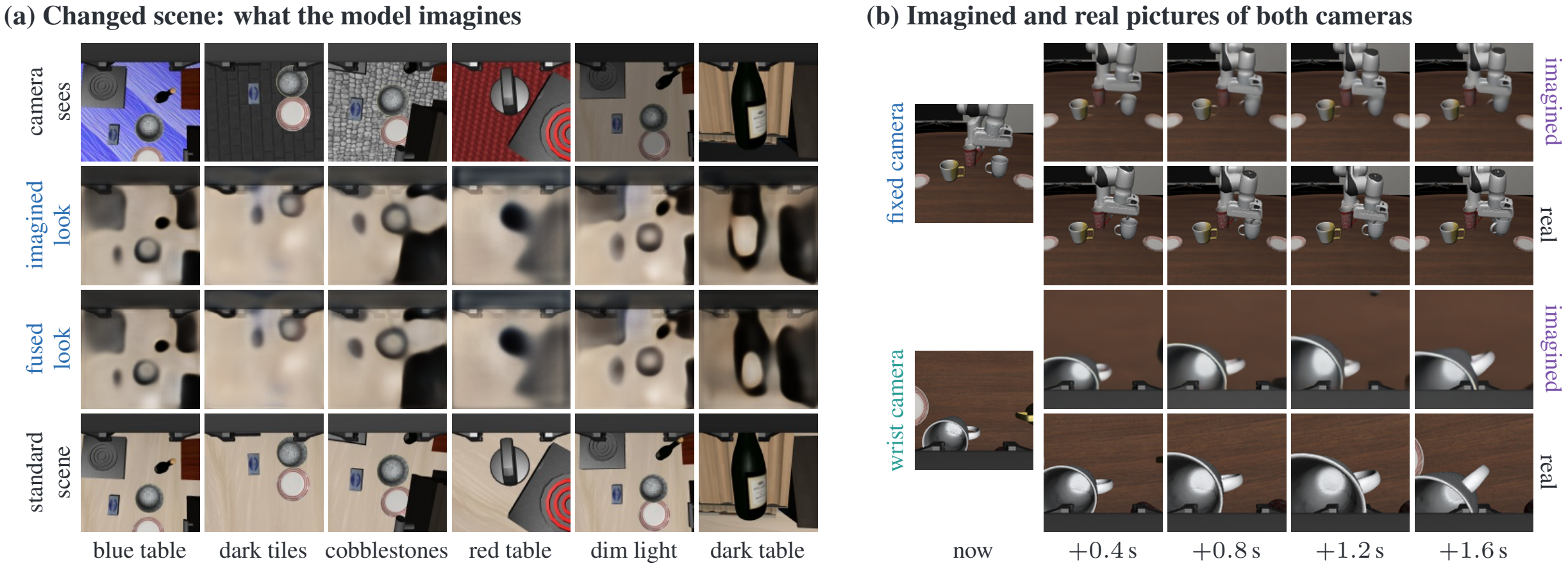}
\caption{\textbf{What \method{} imagines.} Two decoders, trained for the figures only, turn the vectors of the model into pictures. (a) One moment of a task in each of six changed scenes: the picture of the wrist camera, the imagined look, the fused look of \cref{eq:look}, and the same moment in the standard scene. (b) One complete imagination at a moment of an unseen demonstration, for both cameras, and the real pictures at the same times.}
\label{fig:imagine}
\end{figure*}

Panel (b) and \cref{fig:imagine}b show moments of demonstrations that neither the memory nor $f_\theta$ has seen.
\method{} imagines the commands and then the features of the pictures that both cameras will see after 4, 8, \dots, 32 commands.
A small network, trained for these figures only, turns such features into pictures. The model does not use it.

\para{First step and later steps of $f_\theta$.}
We test the denoiser at \nJudgeN{} moments of demonstrations that its training has not used.
\Cref{prop:first,prop:later} predict three results: the first step is the best single answer, a finished imagination has up to twice its squared error, and the mean of many finished imaginations returns to the first step.
Asked for the commands at the highest noise, $f_\theta$ adds almost nothing to the memory: its answer has \nFirstRatio{} times the squared error of the recalled commands.
For the commands, the squared error of the hand after ten commands is \nJudgeOne{} times that of the recalled commands for one finished imagination and \nJudgeEight{} times for the mean of eight.
For the pictures, the model receives the demonstrated commands, and \cref{tab:pictures} gives the same order for both cameras and all times.

\begin{table}[t]
\centering
\footnotesize
\setlength{\tabcolsep}{4pt}
\caption{\textbf{Error of the imagined pictures} at \nJudgeN{} moments of unseen demonstrations, relative to a picture that stays as it is (\%), after 4 to 32 commands.}
\label{tab:pictures}
\begin{tabular}{@{}lcccccccc@{}}
\toprule
& \multicolumn{4}{c}{Fixed camera} & \multicolumn{4}{c}{Wrist camera} \\
\cmidrule(lr){2-5}\cmidrule(l){6-9}
& 4 & 8 & 16 & 32 & 4 & 8 & 16 & 32 \\
\midrule
\nPicRows
\bottomrule
\end{tabular}
\end{table}

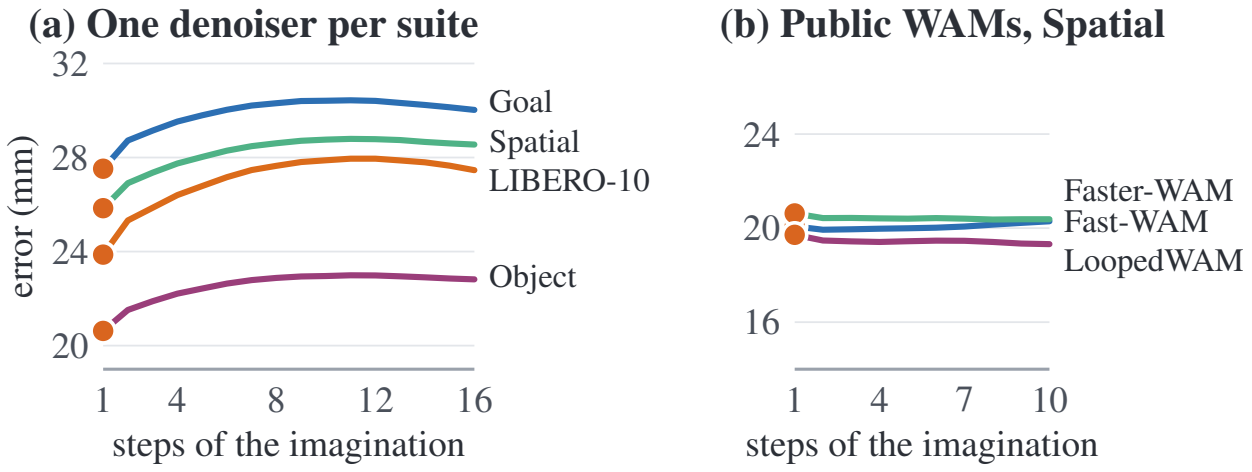
\begin{figure}[t]
\centering
\resizebox{\columnwidth}{!}{\begin{tikzpicture}[x=1cm,y=1cm]
\node[font=\fontsize{8}{9}\selectfont\bfseries, text=cInk, anchor=south west, inner sep=0pt] at (-0.520,2.220) {(a) One denoiser per suite};
\draw[cGrid, line width=0.35pt] (0.000,0.162) -- (2.550,0.162);
\node[font=\fontsize{7.2}{8.4}\selectfont, text=cTxt, anchor=east, inner sep=1.5pt] at (-0.040,0.162) {20};
\draw[cGrid, line width=0.35pt] (0.000,0.808) -- (2.550,0.808);
\node[font=\fontsize{7.2}{8.4}\selectfont, text=cTxt, anchor=east, inner sep=1.5pt] at (-0.040,0.808) {24};
\draw[cGrid, line width=0.35pt] (0.000,1.454) -- (2.550,1.454);
\node[font=\fontsize{7.2}{8.4}\selectfont, text=cTxt, anchor=east, inner sep=1.5pt] at (-0.040,1.454) {28};
\draw[cGrid, line width=0.35pt] (0.000,2.100) -- (2.550,2.100);
\node[font=\fontsize{7.2}{8.4}\selectfont, text=cTxt, anchor=east, inner sep=1.5pt] at (-0.040,2.100) {32};
\draw[cAxis, line width=0.6pt] (0.000,0.000) -- (2.550,0.000);
\node[font=\fontsize{7.2}{8.4}\selectfont, text=cTxt, anchor=north, inner sep=1.5pt, align=center] at (0.000,-0.060) {1};
\node[font=\fontsize{7.2}{8.4}\selectfont, text=cTxt, anchor=north, inner sep=1.5pt, align=center] at (0.510,-0.060) {4};
\node[font=\fontsize{7.2}{8.4}\selectfont, text=cTxt, anchor=north, inner sep=1.5pt, align=center] at (1.190,-0.060) {8};
\node[font=\fontsize{7.2}{8.4}\selectfont, text=cTxt, anchor=north, inner sep=1.5pt, align=center] at (1.870,-0.060) {12};
\node[font=\fontsize{7.2}{8.4}\selectfont, text=cTxt, anchor=north, inner sep=1.5pt, align=center] at (2.550,-0.060) {16};
\node[font=\fontsize{7.2}{8.4}\selectfont, text=cInk, anchor=north, inner sep=1pt] at (1.275,-0.380) {steps of the imagination};
\node[font=\fontsize{7.2}{8.4}\selectfont, text=cInk, rotate=90, anchor=south, inner sep=1pt] at (-0.400,1.050) {error (mm)};
\draw[sGo, line width=1.2pt, line join=round, line cap=round] (0.000,1.377) -- (0.170,1.571) -- (0.340,1.639) -- (0.510,1.701) -- (0.680,1.744) -- (0.850,1.782) -- (1.020,1.811) -- (1.190,1.827) -- (1.360,1.842) -- (1.530,1.844) -- (1.700,1.847) -- (1.870,1.843) -- (2.040,1.829) -- (2.210,1.815) -- (2.380,1.799) -- (2.550,1.781);
\fill[white] (0.000,1.377) circle (0.095);\fill[cMem] (0.000,1.377) circle (0.070);
\node[font=\fontsize{6.4}{7.5}\selectfont, text=cInk, anchor=west, inner sep=1pt] at (2.610,1.841) {Goal};
\draw[sSp, line width=1.2pt, line join=round, line cap=round] (0.000,1.106) -- (0.170,1.278) -- (0.340,1.350) -- (0.510,1.413) -- (0.680,1.458) -- (0.850,1.501) -- (1.020,1.532) -- (1.190,1.552) -- (1.360,1.569) -- (1.530,1.577) -- (1.700,1.582) -- (1.870,1.580) -- (2.040,1.574) -- (2.210,1.561) -- (2.380,1.551) -- (2.550,1.543);
\fill[white] (0.000,1.106) circle (0.095);\fill[cMem] (0.000,1.106) circle (0.070);
\node[font=\fontsize{6.4}{7.5}\selectfont, text=cInk, anchor=west, inner sep=1pt] at (2.610,1.543) {Spatial};
\draw[sLo, line width=1.2pt, line join=round, line cap=round] (0.000,0.787) -- (0.170,1.022) -- (0.340,1.109) -- (0.510,1.196) -- (0.680,1.258) -- (0.850,1.319) -- (1.020,1.368) -- (1.190,1.397) -- (1.360,1.423) -- (1.530,1.435) -- (1.700,1.446) -- (1.870,1.446) -- (2.040,1.434) -- (2.210,1.421) -- (2.380,1.398) -- (2.550,1.367);
\fill[white] (0.000,0.787) circle (0.095);\fill[cMem] (0.000,0.787) circle (0.070);
\node[font=\fontsize{6.4}{7.5}\selectfont, text=cInk, anchor=west, inner sep=1pt] at (2.610,1.297) {LIBERO-10};
\draw[sOb, line width=1.2pt, line join=round, line cap=round] (0.000,0.263) -- (0.170,0.407) -- (0.340,0.467) -- (0.510,0.519) -- (0.680,0.554) -- (0.850,0.588) -- (1.020,0.612) -- (1.190,0.627) -- (1.360,0.637) -- (1.530,0.640) -- (1.700,0.645) -- (1.870,0.644) -- (2.040,0.638) -- (2.210,0.631) -- (2.380,0.623) -- (2.550,0.617);
\fill[white] (0.000,0.263) circle (0.095);\fill[cMem] (0.000,0.263) circle (0.070);
\node[font=\fontsize{6.4}{7.5}\selectfont, text=cInk, anchor=west, inner sep=1pt] at (2.610,0.617) {Object};
\node[font=\fontsize{8}{9}\selectfont\bfseries, text=cInk, anchor=south west, inner sep=0pt] at (4.230,2.220) {(b) Public WAMs, Spatial};
\draw[cGrid, line width=0.35pt] (4.750,0.323) -- (6.500,0.323);
\node[font=\fontsize{7.2}{8.4}\selectfont, text=cTxt, anchor=east, inner sep=1.5pt] at (4.710,0.323) {16};
\draw[cGrid, line width=0.35pt] (4.750,0.969) -- (6.500,0.969);
\node[font=\fontsize{7.2}{8.4}\selectfont, text=cTxt, anchor=east, inner sep=1.5pt] at (4.710,0.969) {20};
\draw[cGrid, line width=0.35pt] (4.750,1.615) -- (6.500,1.615);
\node[font=\fontsize{7.2}{8.4}\selectfont, text=cTxt, anchor=east, inner sep=1.5pt] at (4.710,1.615) {24};
\draw[cAxis, line width=0.6pt] (4.750,0.000) -- (6.500,0.000);
\node[font=\fontsize{7.2}{8.4}\selectfont, text=cTxt, anchor=north, inner sep=1.5pt, align=center] at (4.750,-0.060) {1};
\node[font=\fontsize{7.2}{8.4}\selectfont, text=cTxt, anchor=north, inner sep=1.5pt, align=center] at (5.333,-0.060) {4};
\node[font=\fontsize{7.2}{8.4}\selectfont, text=cTxt, anchor=north, inner sep=1.5pt, align=center] at (5.917,-0.060) {7};
\node[font=\fontsize{7.2}{8.4}\selectfont, text=cTxt, anchor=north, inner sep=1.5pt, align=center] at (6.500,-0.060) {10};
\node[font=\fontsize{7.2}{8.4}\selectfont, text=cInk, anchor=north, inner sep=1pt] at (5.625,-0.380) {steps of the imagination};
\draw[sGo, line width=1.2pt, line join=round, line cap=round] (4.750,0.981) -- (4.944,0.958) -- (5.139,0.961) -- (5.333,0.965) -- (5.528,0.968) -- (5.722,0.972) -- (5.917,0.980) -- (6.111,0.993) -- (6.306,1.005) -- (6.500,1.016);
\fill[white] (4.750,0.981) circle (0.095);\fill[cMem] (4.750,0.981) circle (0.070);
\node[font=\fontsize{6.4}{7.5}\selectfont, text=cInk, anchor=west, inner sep=1pt] at (6.560,1.016) {Fast-WAM};
\draw[sSp, line width=1.2pt, line join=round, line cap=round] (4.750,1.070) -- (4.944,1.038) -- (5.139,1.039) -- (5.333,1.036) -- (5.528,1.034) -- (5.722,1.038) -- (5.917,1.034) -- (6.111,1.028) -- (6.306,1.030) -- (6.500,1.030);
\fill[white] (4.750,1.070) circle (0.095);\fill[cMem] (4.750,1.070) circle (0.070);
\node[font=\fontsize{6.4}{7.5}\selectfont, text=cInk, anchor=west, inner sep=1pt] at (6.560,1.230) {Faster-WAM};
\draw[sOb, line width=1.2pt, line join=round, line cap=round] (4.750,0.923) -- (4.944,0.884) -- (5.139,0.878) -- (5.333,0.874) -- (5.528,0.879) -- (5.722,0.883) -- (5.917,0.882) -- (6.111,0.874) -- (6.306,0.863) -- (6.500,0.859);
\fill[white] (4.750,0.923) circle (0.095);\fill[cMem] (4.750,0.923) circle (0.070);
\node[font=\fontsize{6.4}{7.5}\selectfont, text=cInk, anchor=west, inner sep=1pt] at (6.560,0.729) {LoopedWAM};
\end{tikzpicture}}
\caption{\textbf{Error against the demonstrator after every step} (hand after ten commands, root mean square). The first step (orange dot) is the intuition. (a) One denoiser per suite, stopped after 1 to 16 steps, on unseen demonstrations. (b) Three public WAMs, stopped after 1 to 10 steps, on 200 looks of the standard demonstrations of the LIBERO-Spatial suite.}
\label{fig:errsteps}
\end{figure}

\para{Error after every step.}
\Cref{fig:errsteps}a uses a residual network that predicts the clean commands and the motion of the hand from inputs of all 100 noise levels.
At the highest level, its input carries nothing of $x_0$, which is the case of \cref{prop:first}.
It is trained on the same 45 demonstrations per task as the memory, and all 34{,}029 states of the other five serve for the measurement.
Over the 16 steps, the squared error rises to 1.2 to 1.3 times its first value. This is the order of \cref{prop:later}, but less than the factor of two of an exact denoiser, because the finished samples of a trained network spread less than the demonstrations do.
In the public WAMs (\cref{fig:errsteps}b), the error stays nearly the same over all steps.

\para{Gains in public WAMs.}
We repeat the measurement with the released weights of three public WAMs, their own preprocessing, and their standard schedule of ten flow-matching steps.
With $x_\sigma=(1-\sigma)\,x_0+\sigma\,\varepsilon$ and the predicted velocity $w$, the draft is $m=x_\sigma/(1-\sigma)$, its noise is $R=\sigma^2/(1-\sigma)^2$, and the answer of a step is $x_\sigma-\sigma w$.
The directions are the 24 principal directions of the finished action chunks of 32 commands around their mean for the same look.
We use two sets of looks: 200 looks of the standard demonstrations of LIBERO-Spatial with 16 imaginations each, and 100 looks at changed scenes of LIBERO-Plus with eight imaginations each.
The latter are recorded in closed-loop runs of Faster-WAM in 32 changed tasks, eight per suite, which do not belong to the sample of \cref{sec:setup}.
All three models follow the formula on both sets (\cref{tab:law}).
On the changed scenes, the largest gain is \nFastTopNew{} in Fast-WAM and \nLoopedTopNew{} in LoopedWAM, but only \nFasterTopNew{} in Faster-WAM, so that its ten steps nearly repeat the first answer.
By \cref{prop:first}, two draws should lead to the same first answer.
In the public WAMs, they differ by \nPubFirstLo{} to \nPubFirstHi\,mm, which is more than after the second step.
A memory that is trained by regression does not have this error.
\begin{table}[t]
\centering
\footnotesize
\setlength{\tabcolsep}{3.2pt}
\caption{\textbf{Gain of the denoising steps in public WAMs} with their ten standard steps, measured against \cref{eq:step}. $R^2$, dev.: agreement and median deviation over 24 directions and nine steps. Top: largest gain. Two answers: distance between two answers to the same look after the first, second, and last step (mm). Error: distance from the demonstrator after the first and last step (mm).}
\label{tab:law}
\begin{tabular}{lccccc}
\toprule
Model & $R^2$ & dev. & top & two answers & error \\
\midrule
\multicolumn{6}{l}{\emph{Standard demonstrations of LIBERO-Spatial, 200 looks}} \\
Fast-WAM~\cite{fastwam} & 0.999 & 0.0028 & 0.91 & 4.3 / 1.6 / 5.9 & 20.1 / 20.3 \\
Faster-WAM~\cite{fasterwam} & 0.978 & 0.0003 & 0.08 & 3.8 / 0.8 / 1.9 & 20.6 / 20.4 \\
LoopedWAM~\cite{loopedwam} & 0.998 & 0.0015 & 0.79 & 4.5 / 1.4 / 3.1 & 19.7 / 19.3 \\
\midrule
\multicolumn{6}{l}{\emph{Changed scenes of LIBERO-Plus, never seen, 100 looks}} \\
Fast-WAM~\cite{fastwam} & 0.997 & 0.0039 & 1.00 & 4.4 / 1.7 / 6.9 & -- \\
Faster-WAM~\cite{fasterwam} & 0.972 & 0.0002 & 0.17 & 3.9 / 0.8 / 1.8 & -- \\
LoopedWAM~\cite{loopedwam} & 0.996 & 0.0024 & 0.94 & 4.5 / 1.5 / 3.3 & -- \\
\bottomrule
\end{tabular}
\end{table}

\begin{figure*}[t]
\centering
\resizebox{\textwidth}{!}{\begin{tikzpicture}[x=1cm,y=1cm]
\node[font=\fontsize{8.8}{10}\selectfont\bfseries, text=cInk, anchor=south west, inner sep=0pt] at (0.050,2.880) {(a) Trust in each camera};
\draw[cGrid, line width=0.35pt] (1.600,0) -- (1.600,2.700);
\draw[cGrid, line width=0.35pt] (4.300,0) -- (4.300,2.700);
\draw[cGrid, line width=0.35pt] (7.000,0) -- (7.000,2.700);
\draw[cAxis, line width=0.6pt] (1.600,0.000) -- (7.000,0.000);
\node[font=\fontsize{7.8}{9}\selectfont, text=cTxt, anchor=north, inner sep=1.5pt, align=center] at (1.600,-0.060) {0};
\node[font=\fontsize{7.8}{9}\selectfont, text=cTxt, anchor=north, inner sep=1.5pt, align=center] at (4.300,-0.060) {0.5};
\node[font=\fontsize{7.8}{9}\selectfont, text=cTxt, anchor=north, inner sep=1.5pt, align=center] at (7.000,-0.060) {1};
\node[font=\fontsize{7.8}{9}\selectfont, text=cInk, anchor=north, inner sep=1pt] at (4.300,-0.420) {trust $g^k$ in the picture};
\draw[cAxis, line width=0.8pt] (1.713,2.506) -- (6.258,2.506);
\fill[white] (1.713,2.506) circle (0.100);\fill[cSee] (1.713,2.506) circle (0.075);
\fill[white] (6.258,2.506) circle (0.100);\fill[cWri] (6.258,2.506) circle (0.075);
\node[font=\fontsize{7.8}{9}\selectfont, text=cInk, anchor=east, inner sep=1.5pt] at (1.520,2.506) {camera};
\draw[cAxis, line width=0.8pt] (2.036,2.121) -- (6.164,2.121);
\fill[white] (2.036,2.121) circle (0.100);\fill[cSee] (2.036,2.121) circle (0.075);
\fill[white] (6.164,2.121) circle (0.100);\fill[cWri] (6.164,2.121) circle (0.075);
\node[font=\fontsize{7.8}{9}\selectfont, text=cInk, anchor=east, inner sep=1.5pt] at (1.520,2.121) {noise};
\draw[cAxis, line width=0.8pt] (3.719,1.736) -- (3.861,1.736);
\fill[white] (3.719,1.736) circle (0.100);\fill[cSee] (3.719,1.736) circle (0.075);
\fill[white] (3.861,1.736) circle (0.100);\fill[cWri] (3.861,1.736) circle (0.075);
\node[font=\fontsize{7.8}{9}\selectfont, text=cInk, anchor=east, inner sep=1.5pt] at (1.520,1.736) {background};
\draw[cAxis, line width=0.8pt] (4.462,1.350) -- (5.455,1.350);
\fill[white] (4.462,1.350) circle (0.100);\fill[cSee] (4.462,1.350) circle (0.075);
\fill[white] (5.455,1.350) circle (0.100);\fill[cWri] (5.455,1.350) circle (0.075);
\node[font=\fontsize{7.8}{9}\selectfont, text=cInk, anchor=east, inner sep=1.5pt] at (1.520,1.350) {light};
\draw[cAxis, line width=0.8pt] (6.031,0.965) -- (6.101,0.965);
\fill[white] (6.031,0.965) circle (0.100);\fill[cSee] (6.031,0.965) circle (0.075);
\fill[cWri] (6.101,0.965) circle (0.042);
\node[font=\fontsize{7.8}{9}\selectfont, text=cInk, anchor=east, inner sep=1.5pt] at (1.520,0.965) {language};
\draw[cAxis, line width=0.8pt] (3.686,0.579) -- (5.446,0.579);
\fill[white] (3.686,0.579) circle (0.100);\fill[cSee] (3.686,0.579) circle (0.075);
\fill[white] (5.446,0.579) circle (0.100);\fill[cWri] (5.446,0.579) circle (0.075);
\node[font=\fontsize{7.8}{9}\selectfont, text=cInk, anchor=east, inner sep=1.5pt] at (1.520,0.579) {layout};
\draw[cAxis, line width=0.8pt] (6.261,0.194) -- (6.393,0.194);
\fill[white] (6.261,0.194) circle (0.100);\fill[cSee] (6.261,0.194) circle (0.075);
\fill[white] (6.393,0.194) circle (0.100);\fill[cWri] (6.393,0.194) circle (0.075);
\node[font=\fontsize{7.8}{9}\selectfont, text=cInk, anchor=east, inner sep=1.5pt] at (1.520,0.194) {robot};
\fill[cSee] (1.570,-0.860) circle (.075); \node[font=\fontsize{7.8}{9}\selectfont, text=cInk, anchor=west, inner sep=1.5pt] at (1.680,-0.860) {\strut fixed camera};
\fill[cWri] (3.370,-0.860) circle (.075); \node[font=\fontsize{7.8}{9}\selectfont, text=cInk, anchor=west, inner sep=1.5pt] at (3.480,-0.860) {\strut wrist camera};
\node[font=\fontsize{8.8}{10}\selectfont\bfseries, text=cInk, anchor=south west, inner sep=0pt] at (8.850,2.880) {(b) Depth of the decisions};
\draw[cAxis, line width=0.6pt] (10.400,0.000) -- (16.600,0.000);
\node[font=\fontsize{7.8}{9}\selectfont, text=cTxt, anchor=north, inner sep=1.5pt, align=center] at (10.400,-0.060) {0};
\node[font=\fontsize{7.8}{9}\selectfont, text=cTxt, anchor=north, inner sep=1.5pt, align=center] at (13.500,-0.060) {50};
\node[font=\fontsize{7.8}{9}\selectfont, text=cTxt, anchor=north, inner sep=1.5pt, align=center] at (16.600,-0.060) {100};
\node[font=\fontsize{7.8}{9}\selectfont, text=cInk, anchor=north, inner sep=1pt] at (13.500,-0.420) {share of decisions (\%)};
\node[font=\fontsize{7.8}{9}\selectfont, text=cInk, anchor=east, inner sep=1.5pt] at (10.320,2.506) {camera};
\fill[cMem] (10.400,2.357) rectangle (15.370,2.656);
\fill[cFus] (15.388,2.357) rectangle (16.547,2.656);
\fill[cIma] (16.565,2.357) rectangle (16.577,2.656);
\fill[cRaw] (16.575,2.357) rectangle (16.587,2.656);
\node[font=\fontsize{7.8}{9}\selectfont, text=cInk, anchor=east, inner sep=1.5pt] at (10.320,2.121) {noise};
\fill[cMem] (10.400,1.971) rectangle (15.221,2.271);
\fill[cFus] (15.239,1.971) rectangle (16.340,2.271);
\fill[cIma] (16.358,1.971) rectangle (16.454,2.271);
\fill[cRaw] (16.472,1.971) rectangle (16.582,2.271);
\node[font=\fontsize{7.8}{9}\selectfont, text=cInk, anchor=east, inner sep=1.5pt] at (10.320,1.736) {background};
\fill[cMem] (10.400,1.585) rectangle (15.468,1.885);
\fill[cFus] (15.486,1.585) rectangle (16.465,1.885);
\fill[cIma] (16.483,1.585) rectangle (16.561,1.885);
\fill[cRaw] (16.579,1.585) rectangle (16.591,1.885);
\node[font=\fontsize{7.8}{9}\selectfont, text=cInk, anchor=east, inner sep=1.5pt] at (10.320,1.350) {light};
\fill[cMem] (10.400,1.200) rectangle (15.561,1.500);
\fill[cFus] (15.579,1.200) rectangle (16.568,1.500);
\fill[cIma] (16.586,1.200) rectangle (16.598,1.500);
\fill[cRaw] (16.595,1.200) rectangle (16.607,1.500);
\node[font=\fontsize{7.8}{9}\selectfont, text=cInk, anchor=east, inner sep=1.5pt] at (10.320,0.965) {language};
\fill[cMem] (10.400,0.815) rectangle (15.196,1.115);
\fill[cFus] (15.214,0.815) rectangle (16.403,1.115);
\fill[cIma] (16.421,0.815) rectangle (16.526,1.115);
\fill[cRaw] (16.544,0.815) rectangle (16.582,1.115);
\node[font=\fontsize{7.8}{9}\selectfont, text=cInk, anchor=east, inner sep=1.5pt] at (10.320,0.579) {layout};
\fill[cMem] (10.400,0.429) rectangle (14.897,0.729);
\fill[cFus] (14.915,0.429) rectangle (16.036,0.729);
\fill[cIma] (16.054,0.429) rectangle (16.317,0.729);
\fill[cRaw] (16.335,0.429) rectangle (16.582,0.729);
\node[font=\fontsize{7.8}{9}\selectfont, text=cInk, anchor=east, inner sep=1.5pt] at (10.320,0.194) {robot};
\fill[cMem] (10.400,0.044) rectangle (14.788,0.344);
\fill[cFus] (14.806,0.044) rectangle (15.842,0.344);
\fill[cIma] (15.860,0.044) rectangle (15.872,0.344);
\fill[cRaw] (15.876,0.044) rectangle (16.582,0.344);
\fill[cMem] (9.950,-0.930) rectangle ++(.15,.15); \node[font=\fontsize{7.8}{9}\selectfont, text=cInk, anchor=west, inner sep=1.5pt] at (10.130,-0.860) {\strut first step};
\fill[cFus] (11.230,-0.930) rectangle ++(.15,.15); \node[font=\fontsize{7.8}{9}\selectfont, text=cInk, anchor=west, inner sep=1.5pt] at (11.410,-0.860) {\strut fusion};
\fill[cIma] (12.310,-0.930) rectangle ++(.15,.15); \node[font=\fontsize{7.8}{9}\selectfont, text=cInk, anchor=west, inner sep=1.5pt] at (12.490,-0.860) {\strut later steps};
\fill[cRaw] (13.760,-0.930) rectangle ++(.15,.15); \node[font=\fontsize{7.8}{9}\selectfont, text=cInk, anchor=west, inner sep=1.5pt] at (13.940,-0.860) {\strut other};
\end{tikzpicture}}
\caption{\nMechCaption}
\label{fig:mech}
\end{figure*}

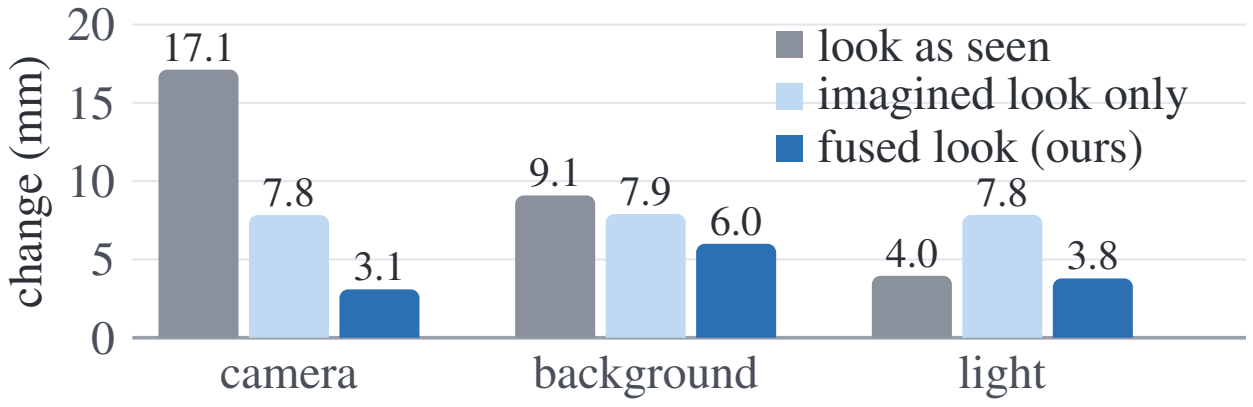
\begin{figure}[t]
\centering
\resizebox{\columnwidth}{!}{\begin{tikzpicture}[x=1cm,y=1cm]
\draw[cGrid, line width=0.35pt] (0.000,0.000) -- (6.400,0.000);
\node[font=\fontsize{7.8}{9}\selectfont, text=cTxt, anchor=east, inner sep=1.5pt] at (-0.040,0.000) {0};
\draw[cGrid, line width=0.35pt] (0.000,0.450) -- (6.400,0.450);
\node[font=\fontsize{7.8}{9}\selectfont, text=cTxt, anchor=east, inner sep=1.5pt] at (-0.040,0.450) {5};
\draw[cGrid, line width=0.35pt] (0.000,0.900) -- (6.400,0.900);
\node[font=\fontsize{7.8}{9}\selectfont, text=cTxt, anchor=east, inner sep=1.5pt] at (-0.040,0.900) {10};
\draw[cGrid, line width=0.35pt] (0.000,1.350) -- (6.400,1.350);
\node[font=\fontsize{7.8}{9}\selectfont, text=cTxt, anchor=east, inner sep=1.5pt] at (-0.040,1.350) {15};
\draw[cGrid, line width=0.35pt] (0.000,1.800) -- (6.400,1.800);
\node[font=\fontsize{7.8}{9}\selectfont, text=cTxt, anchor=east, inner sep=1.5pt] at (-0.040,1.800) {20};
\draw[cAxis, line width=0.6pt] (0.000,0.000) -- (6.400,0.000);
\node[font=\fontsize{7.8}{9}\selectfont, text=cInk, rotate=90, anchor=south, inner sep=1pt] at (-0.420,0.900) {change (mm)};
\fill[cRaw] (0.150,0.000) -- (0.150,1.491) arc (180:90:0.050) -- (0.560,1.541) arc (90:0:0.050) -- (0.610,0.000) -- cycle;
\node[font=\fontsize{6.8}{8}\selectfont, text=cInk, anchor=south, inner sep=1.2pt] at (0.380,1.541) {17.1};
\fill[cExp] (0.670,0.000) -- (0.670,0.655) arc (180:90:0.050) -- (1.080,0.705) arc (90:0:0.050) -- (1.130,0.000) -- cycle;
\node[font=\fontsize{6.8}{8}\selectfont, text=cInk, anchor=south, inner sep=1.2pt] at (0.900,0.705) {7.8};
\fill[cSee] (1.190,0.000) -- (1.190,0.228) arc (180:90:0.050) -- (1.600,0.278) arc (90:0:0.050) -- (1.650,0.000) -- cycle;
\node[font=\fontsize{6.8}{8}\selectfont, text=cInk, anchor=south, inner sep=1.2pt] at (1.420,0.278) {3.1};
\node[font=\fontsize{7.8}{9}\selectfont, text=cTxt, anchor=north, inner sep=0pt] at (0.900,-.06) {\strut camera};
\fill[cRaw] (2.200,0.000) -- (2.200,0.768) arc (180:90:0.050) -- (2.610,0.818) arc (90:0:0.050) -- (2.660,0.000) -- cycle;
\node[font=\fontsize{6.8}{8}\selectfont, text=cInk, anchor=south, inner sep=1.2pt] at (2.430,0.818) {9.1};
\fill[cExp] (2.720,0.000) -- (2.720,0.661) arc (180:90:0.050) -- (3.130,0.711) arc (90:0:0.050) -- (3.180,0.000) -- cycle;
\node[font=\fontsize{6.8}{8}\selectfont, text=cInk, anchor=south, inner sep=1.2pt] at (2.950,0.711) {7.9};
\fill[cSee] (3.240,0.000) -- (3.240,0.490) arc (180:90:0.050) -- (3.650,0.540) arc (90:0:0.050) -- (3.700,0.000) -- cycle;
\node[font=\fontsize{6.8}{8}\selectfont, text=cInk, anchor=south, inner sep=1.2pt] at (3.470,0.540) {6.0};
\node[font=\fontsize{7.8}{9}\selectfont, text=cTxt, anchor=north, inner sep=0pt] at (2.950,-.06) {\strut background};
\fill[cRaw] (4.250,0.000) -- (4.250,0.306) arc (180:90:0.050) -- (4.660,0.356) arc (90:0:0.050) -- (4.710,0.000) -- cycle;
\node[font=\fontsize{6.8}{8}\selectfont, text=cInk, anchor=south, inner sep=1.2pt] at (4.480,0.356) {4.0};
\fill[cExp] (4.770,0.000) -- (4.770,0.656) arc (180:90:0.050) -- (5.180,0.706) arc (90:0:0.050) -- (5.230,0.000) -- cycle;
\node[font=\fontsize{6.8}{8}\selectfont, text=cInk, anchor=south, inner sep=1.2pt] at (5.000,0.706) {7.8};
\fill[cSee] (5.290,0.000) -- (5.290,0.291) arc (180:90:0.050) -- (5.700,0.341) arc (90:0:0.050) -- (5.750,0.000) -- cycle;
\node[font=\fontsize{6.8}{8}\selectfont, text=cInk, anchor=south, inner sep=1.2pt] at (5.520,0.341) {3.8};
\node[font=\fontsize{7.8}{9}\selectfont, text=cTxt, anchor=north, inner sep=0pt] at (5.000,-.06) {\strut light};
\fill[cRaw] (3.700,1.610) rectangle ++(.15,.15); \node[font=\fontsize{7.8}{9}\selectfont, text=cInk, anchor=west, inner sep=1.5pt] at (3.880,1.680) {look as seen};
\fill[cExp] (3.700,1.310) rectangle ++(.15,.15); \node[font=\fontsize{7.8}{9}\selectfont, text=cInk, anchor=west, inner sep=1.5pt] at (3.880,1.380) {imagined look only};
\fill[cSee] (3.700,1.010) rectangle ++(.15,.15); \node[font=\fontsize{7.8}{9}\selectfont, text=cInk, anchor=west, inner sep=1.5pt] at (3.880,1.080) {fused look (ours)};
\end{tikzpicture}}
\caption{\textbf{The imagined look absorbs a changed picture.} Median change of the recalled hand motion when the memory reads a changed scene \emph{as seen}, the \emph{imagined} look alone, or the \emph{fused} look.}
\label{fig:absorb}
\end{figure}

\para{The imagined look absorbs a changed picture.}
\Cref{fig:absorb} shows how far a change of the picture alone moves the recalled motion.
We use three demonstrations per task that neither the memory nor the imagined look has seen.
Every tenth recorded state is drawn in the standard scene and in up to six changed scenes of the same task (three textures, two cameras, and one light), which gives 9{,}248 pairs of looks on Spatial, Goal, and LIBERO-10.
Object is left out, because its recorded states do not reproduce the pictures of its demonstrations.
A moved camera changes the recalled hand motion by \nCamRaw\,mm in the median if the memory reads the look as seen, and by only \nCamFused\,mm if it reads the fused look.
Under a changed light, the picture is still reliable, and the imagined look alone would be worse (\nLightExp\,mm against \nLightRaw\,mm). The fused look follows the better of the two and is the best input for each of the three kinds of change.

\para{Trust for every kind of change.}
In the closed-loop runs on the \nTasks{} changed tasks (\cref{fig:mech}a), the trust in a fixed camera that has been moved falls to \nGcamF, while the wrist camera keeps \nGcamW. New wordings and new start poses lower neither. A new background lowers the trust in both cameras (0.39 and 0.42), and added or moved objects lower it in the fixed camera (0.38): the trust alone tells how far a picture is from the expected one; whether an object has moved is decided by the belief of \cref{eq:belief}.
\nFalseText{}

\para{Confidence and success.}
\Cref{tab:conf} groups the changed tasks by the lowest confidence of the episode.
\nConfText{}
\begin{table}[t]
\centering
\footnotesize
\setlength{\tabcolsep}{5pt}
\caption{\textbf{Confidence and success} on the 1{,}518 changed tasks, grouped by the lowest $T$ of the episode. The last column shows the memory alone on the same tasks.}
\label{tab:conf}
\begin{tabular}{@{}lccc@{}}
\toprule
Lowest $T$ & Tasks & \method{} (\%) & Memory alone (\%) \\
\midrule
above 0.9 & 189 & 100.0 & 78.3 \\
0.1 to 0.9 & 294 & 100.0 & 80.6 \\
below 0.1 & 1{,}035 & 97.2 & 72.0 \\
\bottomrule
\end{tabular}
\end{table}

\para{The imagined look on unseen demonstrations.}
\Cref{tab:expect} gives the values behind \cref{sec:expect} for each suite.
The hand state, the instruction, and the number of grasps explain almost the whole look of the fixed camera, and the look imagined half a second ahead is much closer to the real one than the present look in all suites.
The foreseen place of the hand differs from the real one by \nAheadHandLo{} to \nAheadHandHi\,mm in the median on these demonstrations and by \nAheadRunLo{} to \nAheadRunHi\,mm in the closed-loop runs, depending on the suite.
\begin{table}[t]
\centering
\footnotesize
\setlength{\tabcolsep}{4pt}
\caption{\textbf{Looks imagined half a second ahead}, on the five demonstrations per task that the memory and the imagined look have not seen. \emph{Imagined}: share of the variance of the real look that the imagined look explains (\%). \emph{Present}: the same if the present look is carried on. \emph{Hand}: median distance between the foreseen and the real hand.}
\label{tab:expect}
\begin{tabular}{@{}lccccc@{}}
\toprule
& \multicolumn{2}{c}{Fixed camera} & \multicolumn{2}{c}{Wrist camera} & Hand \\
\cmidrule(lr){2-3}\cmidrule(lr){4-5}
Suite & Imagined & Present & Imagined & Present & (mm) \\
\midrule
Spatial & \textbf{91.6} & 33.1 & \textbf{65.6} & 13.7 & 7.1 \\
Object & \textbf{96.3} & 24.6 & \textbf{78.2} & 18.3 & 4.3 \\
Goal & \textbf{91.6} & 38.2 & \textbf{73.6} & 27.1 & 8.4 \\
LIBERO-10 & \textbf{94.6} & 61.5 & \textbf{80.8} & 56.6 & 4.1 \\
\bottomrule
\end{tabular}
\end{table}

\nImagineText{}

\end{document}